\documentclass[11pt]{article}

\usepackage[preprint]{acl}
\usepackage{times}
\usepackage{latexsym}

\usepackage[T1]{fontenc}
\usepackage[utf8]{inputenc}

\usepackage{microtype}
\usepackage{inconsolata}
\usepackage{graphicx}
\graphicspath{{./}{../}} %
\usepackage{array}
\usepackage{amsthm}

\usepackage{amsmath}
\usepackage{authblk}
\usepackage{amssymb}
\usepackage{parskip}
\usepackage{etoc}

\usepackage{algorithm}
\usepackage{algpseudocode}
\usepackage{caption}
\usepackage{amsmath}
\usepackage{booktabs}
\usepackage{multirow}
\usepackage{adjustbox}
\usepackage{subcaption}
\usepackage{listings}
\usepackage{makecell}
\usepackage[most]{tcolorbox} 
\usepackage{etoc}
\usepackage{color-edits}
\addauthor{kw}{orange}
\addauthor{sx}{red}

\definecolor{editblue}{RGB}{44,86,138}
\addauthor{hh}{editblue}

\usepackage[nameinlink]{cleveref}

\title{How Faithful Is Environment Generation? Shared Drift in LLM-Built Benchmarks}

\DeclareRobustCommand\blackthanks[1]{{\hypersetup{linkcolor=black}\thanks{#1}}}
\newcommand*\samethanks[1][\value{footnote}]{\footnotemark[#1]}

\author{
Sixue Xing\blackthanks{~~These authors contributed equally to this work.}\textsuperscript{\textrm{1}}\quad
Haoyu He\samethanks[\value{footnote}]\textsuperscript{\textrm{2}}\quad
Haibo Tong\samethanks[\value{footnote}]\textsuperscript{\textrm{3}}\quad
Yipin Guo\textsuperscript{\textrm{1}}\\
Ching-Hao Chiu\textsuperscript{\textrm{1}}\quad
Kerui Wu\textsuperscript{\textrm{4}}\quad
Qi R. Wang\textsuperscript{\textrm{2}}\quad
Yiyu Shi\textsuperscript{\textrm{1}} \\\\
\textsuperscript{1}University of Notre Dame \quad
\textsuperscript{2}Northeastern University \\
\textsuperscript{3}University of Illinois Urbana-Champaign \quad
\textsuperscript{4}University of Massachusetts Amherst\\

}

\begin{document}
\maketitle

\etocdepthtag.toc{mtmain}

\begin{abstract}
LLM agents are evaluated and trained in environments that turn their attempts into verdicts, and building these environments is increasingly shared with agents. A generated environment may run without error yet reward behavior that its authors never intended, and this is rarely checked. We ask how faithful environment generation is. We take the maintained version of each benchmark as the reference and call any difference from its verdicts drift, which lets us measure fidelity without human labels. Eight models from six vendors build 14 environments of six kinds, from tool-use apps to hardware design and formal mathematics, and their builds judge 13,409 held-out answers. Builders drift together: the eight count as about one and a half independent ones, so no majority vote beats the best builder alone. Used once, a generated environment rarely has a significant effect on how solvers score, but when solvers refine against its verdicts, some builds lead them away from the reference while reporting success. Information from the reference lowers drift, and which kind helps depends on what is built: a verifier gains most, on average, from being told how to judge, and a whole environment also gains from seeing how the tools behave. A generated environment's own verdicts and other builders' votes thus miss drift that the reference reveals. The code of this paper is available at \url{https://github.com/xingsixue123/fidelity-in-environment-generation}.

\end{abstract}

\section{Introduction}

\begin{figure}[h]
\centering
\includegraphics[width=\columnwidth]{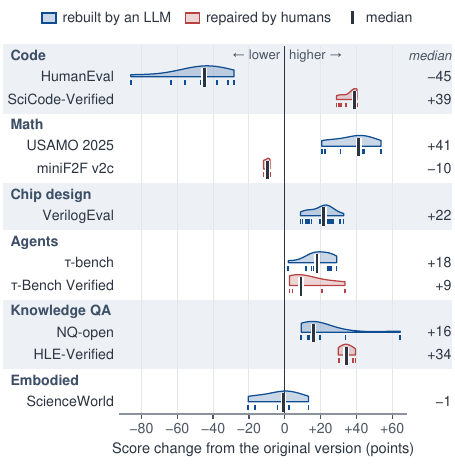}
\caption{\textbf{Rebuilt environments score the same models differently.} Each tick is one model: its score on a version of an environment rebuilt by an LLM (blue) or repaired by humans (red), minus its score on the original version. Curves show how the ticks spread; bars and the right column give medians. In every domain at least one model shifts by 20 points or more. All scores are taken from published results (Appendix~\ref{app:fig1-data}); such changes show that a score depends on how its environment is built.}

\label{fig:rebuild-shift}
\end{figure}

LLM agents have become broadly capable; they resolve real software issues \citep{jimenez2024swebench}, work in terminals \citep{merrill2026terminalbench}, and autonomously complete tasks that take humans hours \citep{kwa2025measuring}. Their progress is driven by optimization against environments that score their attempts, whether by search guided by benchmark scores \citep{zhang2026darwin} or by reinforcement learning from verifiable rewards \citep{lambert2025tulu,guo2025deepseek}. As LLM agents move into new domains, an environment has to exist before agents can be evaluated or improved there: as in web navigation \citep{zhou2024webarena}, terminal use, mathematics \citep{zheng2021minif2f}, and chip design \citep{yu2026chipbench} are measured in benchmarks' environments built for them. By an \emph{environment}, we mean everything that turns an agent's attempt into a verdict: the task statements, the system the agent acts on (tools, data, simulations and resource limits), and the verifier that decides success. An \emph{environment} defines what the agents are optimized for, and its quality bounds what can be learned from it \citep{pan2022effects}.

Building complex environments is increasingly shared with agents. We study this step, \emph{environment generation} \citep{li2026clawenvkit, noronha2026autogym}, where an agent builds an environment from target requirements and specifications.
Generated environments are mostly checked for execution success, internal consistency,  and alignment with design expectations \citep{zhang2025autoenv,li2026clawenvkit,noronha2026autogym,aggarwal2026gym}. How closely their verdicts match the intended ones is rarely measured.

This fidelity cannot be taken for granted. A specification that humans write in natural language inevitably leaves part of its authors' intent unstated \citep{hadfield2017inverse,yang2026prompts}, and an environment in code has to settle it. Figure~\ref{fig:rebuild-shift} shows how sensitive scores are to the way an environment is built: when an environment is rebuilt by an LLM or repaired by humans, the same models score differently. Even widely used benchmarks keep being repaired after release \citep{liu2023your,buchanan2026benchmarks,zhai2026hle}.

We therefore ask how faithful \emph{environment generation} can be: Does a generated environment judge answers as the intended one does? Does working in it change how well solvers do, on a single pass and when they refine against its verdicts? And what kind of information lowers the difference? We take the maintained version of each benchmark  as the \emph{reference}, take its verdicts as the target, and call any difference from it \emph{drift}. Our environment testbed contains 14 public benchmarks of six kinds: tool-use apps, code, algorithm optimization, systems performance, hardware design and formal mathematics. We evaluate eight models from six vendors as builders of verifiers, three of them also of whole environments (Section~\ref{sec:design} and~\ref{sec:env-drift}).

We find that, across builders, verifiers reject 7--51\% of the answers the reference passes but pass only 8--20\% of those it fails. Different models drift on many of the same answers, especially where the benchmark itself has needed repair, and no majority vote beats the best builder alone. On a single pass, a generated environment rarely has a significant effect on how solvers score under the reference, but when solvers refine iteratively, some builds lead them away from the reference while reporting success. Information from the reference lowers drift; a verifier gains most, on average, from being told how to judge, and a  environment also gains from seeing how the tools behave.

In summary, our contributions are:
\begin{itemize}
\item \textbf{Drift in environment generation.} We pose drift as a problem of environment generation: a generated environment works differently from what is intended. 
\item \textbf{A label-free study of fidelity.} A maintained benchmark serves as our reference, so we can measure drift without human labels. We conduct an empirical study on 14 environments and eight models from six vendors.
\item \textbf{From verifiers to whole environments.} We test verifiers on 13,409 held-out answers, and whole environments with solvers that work on a single pass or refine iteratively. We show where drift falls and which information could help to mitigate.

\end{itemize}

\begin{figure*}[h]
    \centering
    \includegraphics[width=\textwidth]{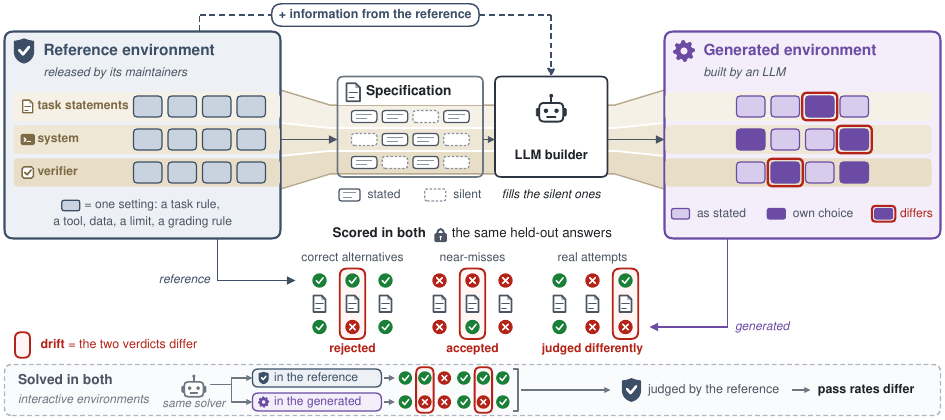}
    \caption{\textbf{Measuring drift without human labels.} An environment's settings sit in three layers: task statements, the system and the verifier. Its specification, which is the reference's own documentation, states some settings and is silent on the rest; LLM builders fill the silent ones, optionally given more information from the reference. (1)~Both environments score the same held-out answers, which the builder never sees; every answer they judge differently is drift. (2)~In interactive environments, the same solver also works in each environment and the reference judges all its answers; a gap in pass rate means the environment changed how the answers were made.}
    \label{fig:design}
\end{figure*}

\section{Related Work}
\label{sec:related}

\noindent\textbf{Models building evaluations.} Models now design evaluations layer by layer: they judge outputs \citep{zheng2023judging}, construct benchmarks \citep{li2025autobencher}, write reward code \citep{ma2024eureka,xie2024text2reward}, and implement whole agent environments, checked for execution success or internal consistency \citep{zhang2025autoenv,li2026clawenvkit,noronha2026autogym,aggarwal2026gym}. Human-built benchmarks, in turn, keep being repaired after release \citep{liu2023your,buchanan2026benchmarks,cuadron2025saber,hu2026scicode,zhai2026hle,ospanov2026minif2f}. Closest to our question are evaluations of single generated parts. LLM-generated benchmark items are less challenging than human-authored ones and change model rankings \citep{gill2025has}. In concurrent work, generated verifiers accept 21--70\% of valid solutions but reject 79--96\% of invalid ones \citep{yin2026verifierbench} and err mainly by rejecting correct candidates \citep{zhang2026veritas}, agent-built validation harnesses mirror the reference implementation rather than the specification \citep{zhong2026specguardbench}, and Screen2Bench measures how faithfully reconstructed interfaces reproduce screen recordings \citep{maheshwari2026screen2bench}. We further compare generated verifiers and whole generated environments with the references they are meant to reproduce: verifiers by eight models in six kinds of environment, and whole environments by the answers that solvers make in them.

\noindent\textbf{Underspecification and missing information.} Written goals never state everything their authors want: reward functions are ``merely observations about what the designer actually wants'' \citep{hadfield2017inverse}. Models infer 41.1\% of unstated requirements by default, and this behaviour is fragile across models and prompts \citep{yang2026prompts}; ambiguous agent policies admit several defensible responses, which single-gold scoring counts as agent errors \citep{cao2026policy}. Agents that ask for the missing information improve by up to 74\% \citep{vijayvargiya2026ambig}. These studies concern the solver facing an underspecified request. We further study the builder of the evaluation, and measure which information from the reference mitigates its drift.

\noindent\textbf{Correlated errors and homogenization.} Language models err alike: on HELM, two models agree about 60\% of the time when both are wrong \citep{kim2025correlated}, and errors grow more similar as capabilities increase \citep{goel2025great}. Groups of models therefore carry less information than their size suggests: nine LLM judges yield 2.2--2.5 effective votes \citep{kohli2026nine}, 142 public reward models count as 2.6 independent ones \citep{yue2026taught}, and repeated agent runs make collectively less diverse analysis choices than human teams \citep{alizadeh2026evaluatinghumaninterventionmitigate}. When many decision-makers rely on the same algorithm, their decisions can get worse overall even if the algorithm is accurate \cite{kleinberg2021algorithmic}, and the same people can receive the same outcome everywhere \cite{bommasani2022picking}. These results concern answers, judgments, analyses, and decisions. We further show that environments built by different vendors drift from the reference in the same places, so that our builders act like fewer than two independent ones; because an environment defines what solvers are optimized for, its shared drift reaches every solver scored in it.

\section{Study Design}
\label{sec:design}

If an environment diverges far away from real world practice, or ranks a weaker solution above a stronger one, such benchmark distortion is not what we want. We therefore compare each generated environment with a \emph{reference}, a maintained golden version of the benchmark. The reference environment's verdict is the target: we call any difference from it \emph{drift}, in the verdicts or in the answers made in the environment. We try to measure drifts in \emph{environment generation} without human labels.

Generally, an environment has three layers: the task statements, the system a solver acts on, and the verifier that decides each verdict (Figure~\ref{fig:design}). In autonomous \emph{environment generation}, a coding agent acts as builder and composes the environment from the human-planned specification, together with the necessary material which the benchmark gives its solvers. A natural-language specification cannot fully capture its authors’ intent, leaving some edge cases unspecified; whereas a built environment is executable code and has to be decisive. We establish this contract fidelity problem of how closely a generated environment matches the reference's verdicts, with 14 environments of six kinds (Appendix~\ref{app:envs}):
\begin{itemize}
\item \textbf{Tool-use apps:} Banking and Workspace \citep{debenedetti2024agentdojo}, Shopping \citep{li2026agentdyn}, Hotel \citep{li2026sopbench}, Reminders \citep{lu2025toolsandbox} and WorkBench \citep{styles2024workbench}; the builder writes the verifier.
\item \textbf{Code generation:} EvalPlus \citep{liu2023your}; the builder writes the test suite.
\item \textbf{Algorithm optimization:} AlgoTune \citep{press2026algotune} and Frontier-CS \citep{mang2025frontiercs}; the builder writes the output checkers.
\item \textbf{Systems performance:} kernel take-home \citep{anthropic2026takehome} and transaction scheduling \citep{cheng2025barbarians}; the builder writes the evaluator.
\item \textbf{Hardware design:} ChipBench \citep{yu2026chipbench}; the builder writes the testbenches.
\item \textbf{Formal mathematics:} miniF2F \citep{zheng2021minif2f} and ProofNet \citep{azerbayev2023proofnet}; the builder writes the Lean statements.
\end{itemize}

We first study the \emph{drift} of verifiers (Section~\ref{sec:verifier-drift}). The verifier can be built alone, since it can be isolated from the rest of the environment \citep{yin2026verifierbench,zhang2026veritas}. Both reference verifier and generated verifier judge the same static held-out answers, drawn from three sources: answers released with the benchmark, answers that models produced in the reference, and mutants or probes that we constructed (Table~\ref{tab:answers}). A generated verifier's \emph{drift} can be observed on two metrics: it may reject an answer the reference passes, a false negative (FN); or passes an answer the reference fails, a false positive (FP). We report the FP and FN rate over the held-out answers; a perfectly faithful verifier should have both at zero.

We then study the drift of the whole environment (Section~\ref{sec:env-drift}). Here the builder composes the full system, and the answers are no longer static: same solver models attempt the same tasks in the reference and generated environment. A generated environment's \emph{drift} can then be observed in two ways: the answers made in it may pass the reference at a different rate than the answers made in the reference, so working in it changed them; or it may pass the same answers at a different rate than the reference does, so it judges them differently. We report both differences in pass rate; a faithful environment has both at zero, up to sampling noise, which we test in each environment (Appendix~\ref{app:env_diff_setup}).

Eight models from six vendors act as builders, each in one agent harness (Appendix~\ref{app:verifier_diff_setup}):
\begin{itemize}
\item \textbf{Claude Code:} Claude Opus 5.5 (Opus) and Claude Sonnet 5.5 (Sonnet);
\item \textbf{Codex CLI:} GPT-6 sol (Sol) and GPT-6 astra (Astra), and DeepSeek-V4.1 flash (DeepSeek), Kimi-K3.1 pro (Kimi) and GLM-5.3 flash (GLM) through their providers' APIs;
\item \textbf{Antigravity CLI:} Gemini 4 Neon (Gemini).
\end{itemize}
We use these eight models as builders, each building every environment three times to measure variability across runs. Studying a whole environment also needs solvers that work in it; we use Opus, GLM, DeepSeek and Kimi as solver models for completing tasks within the environments (Sections~\ref{sec:one-pass} and~\ref{sec:info}, Section~\ref{sec:refinement}).

\section{Verifier Drift}
\label{sec:verifier-drift}

\begin{figure}[t]
\centering
\includegraphics[width=\columnwidth]{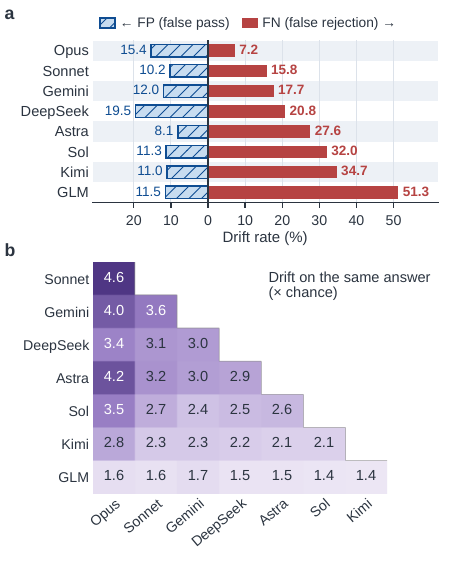}
\caption{\textbf{Verifier side: Spec-only environment builds drift on answers.} Builds of 8 models in the 12 environments with answer pools. (a)~Each model's FN rate and FP rate, both averaged over the model's builds and the 12 environments. (b)~Each cell: how many times as often the two models drift on the same answer as they would by chance, that is, if they drifted independently. A model drifts on an answer when the majority verdict of its builds differs from the reference's.}
\label{fig:drift}
\end{figure}

Verifiers that different models build from the same specification tend to drift in the same places. We study the eight builder models on 14 environments (Appendix~\ref{app:verifier_diff_setup}). The two formal-mathematics environments are reported by false negatives only (Appendix~\ref{app:verifer_drift}).

\paragraph{Builders drift mostly toward rejection.} As prior work finds for generated verifiers \citep{yin2026verifierbench,zhang2026veritas}, no builder reproduces the reference, and most drift through misrejections (Figure~\ref{fig:drift}a). Across builders, verifiers reject 7--51\% of the answers the reference passes but pass only 8--20\% of those it fails. Only Opus errs more often by passing. Part of this lean comes from Hotel: without it, DeepSeek also errs more often by passing, and Sonnet and Gemini are close to balanced. A generated verifier's verdict is therefore no stand-in for the reference's, and the direction of its error depends on who built it.

\paragraph{Builders drift together with high overlap.} If builders erred independently, one builder's drift would usually be another's correct verdict, and comparing two builds would expose most errors. However, when one builder drifts on an answer, another drifts on it 1.4 to 4.6 times as often as it would by chance (Figure~\ref{fig:drift}b). Models from different vendors drift together too: Opus and Astra do so 4.2 times as often as independent drift would give, close to the 4.6 of Opus and Sonnet. The eight builders together carry the information of about one and a half independent ones (Appendix~\ref{app:verifer_drift}).

\paragraph{A majority vote does not remove drift.} A natural safeguard is to let several builders vote. Because their errors coincide, the vote repeats them: the vote of all eight rejects far more correct answers than Opus alone, and its average error is 5.9 points higher. None of the votes among two or more builders does better than Opus (Table~\ref{tab:vote}, Figure~\ref{fig:fig3-appendix}d). A second builder is a better check when it errs in the other direction. The builders split into a lenient group (Opus, Sonnet, Gemini, DeepSeek), which rejects at most 21\% of the answers the reference passes, and a strict group (Astra, Sol, Kimi, GLM), which rejects at least 27\%; on average, a builder from the other group flags 48\% of a builder's drift and one from its own group 36\%, but for DeepSeek and Gemini the other group is no better.

\paragraph{The specification alone does not determine drift.} Independent coding mistakes would coincide only at chance, yet builders from different vendors drift on the same answers more often than that (Figure~\ref{fig:drift}b). An error in the specification could mislead several builders at once, but it cannot be the only cause: given the same text, Opus rejects 7\% of the answers the reference passes and Astra 28\%. How a builder turns the text into a verifier matters too. Section~\ref{sec:origin} asks where the drift falls.

\section{Environment Drift}
\label{sec:env-drift}

Beyond verifier drift on fixed answers, we also examine how generated environments shape solver behavior: solvers work within these environments and refine their answers based on the verdicts they receive. Even when a generated environment shows no significant changes in how solvers score under the reference in one-pass (Section~\ref{sec:one-pass}), once solvers refine against its verdicts, some builds lead them away (Section~\ref{sec:refinement}).

\subsection{Single Pass Evaluation}
\label{sec:one-pass}

We build eight environments in full, three times each by Opus, DeepSeek and Kimi (Appendix~\ref{app:env_diff_setup}). Three solver models, GLM, DeepSeek and Kimi, answer the same tasks twice in the reference and twice in each build.

\begin{figure}[t]
\centering
\includegraphics[width=\columnwidth]{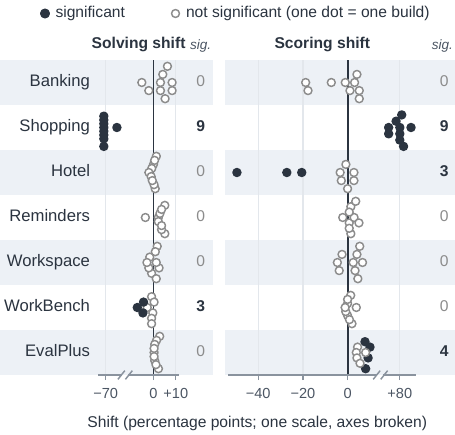}
\caption{\textbf{Outside Shopping, generated environments used once rarely change how solvers score under the reference, but a few builds judge the same answers very differently.} One dot per build: three builds each by Opus, DeepSeek and Kimi in seven environments. Solving shift: the reference's pass rate on the answers made in the build, minus its pass rate on the answers made in the reference. Scoring shift: the build's own pass rate on the answers made in it, minus the reference's pass rate on the same answers. Filled dots are significant (adjusted $p<0.05$, separately for each shift); sig.\ counts them per environment, out of nine. The axes are broken to show Shopping. In EvalPlus, solvers write their answers from the task alone, so its solving shift reflects sampling only. Transaction scheduling has a single task and is not tested (Tables~\ref{tab:solving-shift} and~\ref{tab:scoring-shift}).}
\label{fig:env-drift}
\end{figure}

\paragraph{Scores may change little.} Outside Shopping, working in a generated environment rarely has a significant effect on how solvers score: judged by the reference, their answers pass about as often as the answers they make in the reference itself (Figure~\ref{fig:env-drift}, left). The difference is significant in only 12 of the 63 tested builds: all nine Shopping builds, and three WorkBench builds that lower the pass rate by 4 to 7 points.

\paragraph{However, a few builds drift far.} Judging the same answers, most builds give a pass rate close to the reference's, but three Hotel builds give pass rates about 20 to 50 points below the reference's, and four EvalPlus builds 8 to 10 points above (Figure~\ref{fig:env-drift}, right). Two Banking builds lie 18 to 19 points below, but with only 16 tasks this is not significant. A close pass rate does not mean the same verdicts: Kimi's three EvalPlus builds lie only 4 to 6 points above the reference, yet they pass 59\% of the answers it fails; solvers give few such answers, so the pass rate hardly moves (Table~\ref{tab:scoring-shift}). Shopping is the exception: all nine builds drift in both ways, because its reference completes a purchase only after the solver enters a one-time code sent by email, and the specification does not say so.

\subsection{Test-Time Refinement}
\label{sec:refinement}

Single pass rarely changes how solvers score under the reference, but once solvers repeatedly revise their answers against a generated environment's verdicts, some environments pull them away from the optimum. We let Opus, DeepSeek and Kimi revise over rounds against one environment, in Hotel, where three builds judge very differently, and in transaction scheduling, where the verifier makes up most of the environment (Appendix~\ref{app:refine_setup}).

\begin{figure}[!t]
\centering
\includegraphics[width=\columnwidth]{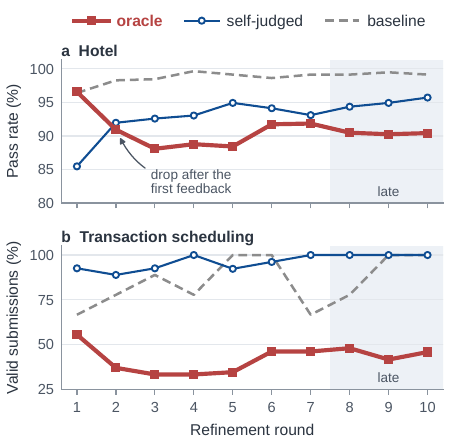}
\caption{\textbf{When solvers repeatedly revise their answers against a build's verdicts, the build can pass more of them while the reference passes fewer.} Rounds 1--10; shaded: the late rounds (8--10), whose averages are in Appendix~\ref{app:refinement}. (a) Hotel: pass rate over the 65 tasks of a round, mean of all nine builds. (b) Transaction scheduling: valid submission rate. Self-judged score: the build's verdicts, which the solvers receive. Oracle score: the reference's verdicts on the same answers. Baseline score: the reference's verdicts on the answers of the same solvers refining in the reference.}
\label{fig:refine}
\end{figure}

In Hotel, some builds pull solvers away from the reference after a single round of feedback (Figure~\ref{fig:refine}a, mean of all nine). At first, solvers do as well as in the reference, yet the builds fail about 15\% of their answers. Once solvers revise, the curves cross: the builds pass more answers, and the reference passes fewer. More rounds do not bring solvers back: in rounds 8 to 10, the builds pass 95\% of the answers and the reference 90\%, against 99\% when solvers refine in the reference itself. Most of this loss comes from two of the nine builds  (Figure~\ref{fig:refine-hotel}): their own pass rate rises from 55\% to 86\%, while the reference's falls from 97\% to 67\%. Solvers learn the builds' mistakes and the builds report this as progress.

In transaction scheduling, revising in a build often failed to fix the programs the reference finds invalid. In rounds 8 to 10, 93\% of the programs are valid when solvers revise in the reference, but 45\% in a build, which calls them all valid (Figure~\ref{fig:refine}b).

\paragraph{Solvers learn a build's mistakes.} In both environments, the builds' own verdicts report a success the reference does not grant, as when language models refine their outputs against imperfect feedback \citep{pan2024feedback}.

\section{Information from the Reference}
\label{sec:info}

In addition to building from the specification alone (Section~\ref{sec:design}), we give builders information from the reference and ask which kind could mitigate drift. Before the build starts, the builder also receives one correct answer to each task, three graded examples per task, or answers to the questions the specification leaves open on how answers are judged (Appendix~\ref{app:info}). Whole environments have one more kind, which adds answers on how the tools behave.

\begin{figure}[t]
\centering
\includegraphics[width=\columnwidth]{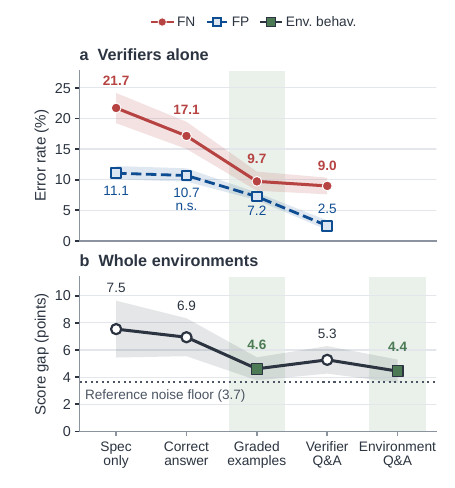}
\caption{\textbf{Information from the reference lowers drift; the verifier gains most from answers on judging, and the whole environment also gains from seeing how the tools behave.} (a)~Verifiers built alone: mean FN and FP rate on nine environments and seven builder models; n.s.: not significantly different from Spec only. (b)~Six tool-use apps built whole by Opus, DeepSeek and Kimi. Score gap: the absolute difference between the pass rate a build reports for a solver and that solver's pass rate in the reference. Noise floor: the same solvers run again in the reference. Shading around the lines: 95\% bootstrap intervals~(a), $\pm$1.96 standard errors~(b). Green: the levels that show how the tools behave. Verifier Q\&A: answers on how answers are judged; Environment Q\&A adds answers on how the tools behave. Details: Appendix~\ref{app:info}.
}
\label{fig:info}
\end{figure}

\paragraph{Every kind of information helps the verifier.} Seven models build verifiers alone in nine environments. From the specification alone to the answers on judging, FN falls from 21.7\% to 9.0\% and FP from 11.1\% to 2.5\% (Figure~\ref{fig:info}a). One correct answer shows the builder only what passes, and it lowers FN but barely moves FP. The answers on judging give the lowest rates on both.

\paragraph{Whole environments gain from how the tools behave.} Built from the specification alone, the six tool-use apps report solvers' pass rates 7.5 points off the reference on average (Figure~\ref{fig:info}b). Answers on judging lower this gap to 5.3, and graded examples and answers on how the tools behave to within a point of the 3.7 that sampling alone leaves. Both show how the tools respond; a correct answer, with calls but no results, lowers the gap least. The two levels lie below answers on judging in five of the six apps, though on average by less than a point.

\paragraph{Information efficiency.} Information from the reference lowers drift, while it has a cost because someone has to write it, grade it or explain it. One correct answer per task asks for the least: it shows what passes, but not what should fail or how the tools respond. Graded examples usually show both and lowers drift further, but every task needs its own attempts and a working version of the environment that can already grade them. Answers to questions need only someone who knows how the environment should behave, and one answer can settle a rule for many tasks. Fewer of them can lower drift about as far as graded examples do (Appendix~\ref{app:info}). Answers on judging bring a verifier's error, the mean of its FN and FP rates, down to 5.7\%, against 8.5\% with the examples, and answers on both judging and the tools leave whole environments with a small score gap, 4.4 points only. This suggests that authors may first handle what their specification leaves open, before they collect and grade examples.

In general, more information from the reference makes environment generation more faithful, but the kind of information matters too: a verifier needs to know what should fail, and a whole environment also how its tools behave. Answers on judging also remove most of the errors that builders share, but the errors that remain are still made together (Appendix~\ref{app:info_shared}).

\section{Where Does Drift Come From?}
\label{sec:origin}

Builders drift on the same answers (Section~\ref{sec:verifier-drift}), and the helpful information lowers their drift (Section~\ref{sec:info}). Both suggest that drift falls on particular judgments, those that are hard to get right. Earlier versions of the same environments let us test this.

\paragraph{Drift falls where an earlier version needed repair.} In eight environments, the reference repairs an earlier version (Appendices~\ref{app:maintenance} and~\ref{app:human-versions}). On tasks whose specification text stayed the same, the two versions judge some answers differently. On average over the environments, builders drift on 41\% of these answers, against 16\% of the others. The gap has the same direction in all eight environments and is significant in five. It also indicates where builders drift together: such answers make up 9\% of those on which no builder drifts, but 53\% of those on which at least six of the eight do.

\paragraph{Verbatim recall does not explain it.} A builder model might simply remember the earlier version of the benchmarks from its training sample. Yet models that recall more do not drift more, and DeepSeek and GLM, which recall none of the public files we probe, show the same gap (Appendix~\ref{app:recall}).

Drift is thus not scattered noise. It gathers on the judgments that simple natural language texts leave hard to settle, where the earlier version needed repair as well. A benchmark's repair history can therefore show where a generated environment needs checking, and answers from the reference tell its builder how to judge there (Section~\ref{sec:info}).

\section{Discussion}
\label{sec:discusion}

\paragraph{Drift is partly missing information, and builders share much of the rest.} An agent can list the decisions a specification leaves open, but the answers have to come from outside it. Given answers from the reference, builders make far fewer errors (Section~\ref{sec:info}), so part of drift is missing information. The errors that remain are still made together (Appendix~\ref{app:info_shared}), and a vote only repeats shared errors (Section~\ref{sec:verifier-drift}). Builders can still show where to look. All eight err together on at most a fifth of any one builder's drift, so most drift falls where they disagree, although a single second builder flags less than half of it on average (Section~\ref{sec:verifier-drift}). Builds can also miss later repairs. Maintainers, including us, keep correcting verdicts after release (Appendix~\ref{app:maintenance}). Where the text stays the same, a new build can repeat the earlier verdict: in five of the eight environments with an earlier version and an answer pool, four of them repaired by us, drift falls on the changed verdicts more often than chance (Section~\ref{sec:origin}). In both cases, another build from the same text cannot settle which verdict the authors want.

\paragraph{Building in real-world practice.} For benchmarks practitioners working in new domain, it is important to supply what the text leaves out. We suggest three steps. \emph{Before building}, an agent lists what the specification leaves open, on judging and on tools, and the authors' answers are fixed and given to the builder with the specification. \emph{After building}, the authors check the verifier where builds by several different models disagree, and a sample of the other answers it rejects and passes, since builders also share errors and err in both directions (Section~\ref{sec:verifier-drift}). \emph{While solvers refine}, the authors follow what solvers do, such as which tools they call, and not only how they score, because the score comes from the environment under test (Section~\ref{sec:refinement}). Corrections are added to the fixed answers, so that the next build starts from them. We tested only the first step, with answers from the reference rather than from human authors.

\section{Conclusion}
\label{sec:conclusion}

We asked how faithful environment generation is. With a maintained version of each benchmark as the reference, we measured drift from its verdicts without human labels: for verifiers that eight models build in 14 environments, and for whole environments that three of them build in eight. No builder reproduces the reference: across builders, verifiers reject 7--51\% of the answers it passes and pass 8--20\% of those it fails. What this does to solvers depends on how an environment is used. Working in it once rarely changes how they score under the reference, but in the two environments where they refined against a build's verdicts, some builds led them away from it. Builders drift together, so voting among them does not remove drift. Information from the reference lowers it, and how far depends on the kind of information, not only on its amount. As more agents are evaluated and trained in environments that agents build, an error in an environment is no longer one model's mistake: every model scored there meets it, and builders from different vendors may repeat it. A generated environment is therefore best treated as a draft until the people who want it have settled what its specification leaves open and checked how it judges. Whether human authors can do this as well as a reference does, and how drift carries over into training, remain open.

\newpage

\section*{Limitations}

Drift measures agreement with the reference, not correctness: where the reference itself is wrong, a build that judges an answer correctly counts as drift. FN and FP rates are measured on finite answer pools, part of which we constructed as mutants and probes, and another pool would give other rates. Each builder model runs in one agent harness at one reasoning effort, so differences between builders also reflect their harnesses and efforts. Whole environments are built by three of the eight models in eight environments, and refinement is run in two of them. Kernel take-home and transaction scheduling have a single task each, the two formal-mathematics environments are reported by false negatives only, and all 14 specifications are in English.

\bibliography{custom}

\begin{thebibliography}{62}
\providecommand{\natexlab}[1]{#1}

\bibitem[{Aggarwal et~al.(2026)Aggarwal, Neubig, and Welleck}]{aggarwal2026gym}
Pranjal Aggarwal, Graham Neubig, and Sean Welleck. 2026.
\newblock Gym-anything: Turn any software into an agent environment.
\newblock In \emph{The Fortieth Annual Conference on Neural Information Processing Systems}.

\bibitem[{Alizadeh et~al.(2026)Alizadeh, Herrmann, Mosleh, Gilardi, and Kasneci}]{alizadeh2026evaluatinghumaninterventionmitigate}
Meysam Alizadeh, Nils~A. Herrmann, Mohsen Mosleh, Fabrizio Gilardi, and Enkelejda Kasneci. 2026.
\newblock \href {https://arxiv.org/abs/2612.13140} {Evaluating human intervention to mitigate methodological homogenization in ai-assisted research}.
\newblock \emph{Preprint}, arXiv:2612.13140.

\bibitem[{{Anthropic}(2026)}]{anthropic2026takehome}
{Anthropic}. 2026.
\newblock Original performance take-home.
\newblock \url{https://github.com/anthropics/original_performance_takehome}.

\bibitem[{Azerbayev et~al.(2023)Azerbayev, Piotrowski, Schoelkopf, Ayers, Radev, and Avigad}]{azerbayev2023proofnet}
Zhangir Azerbayev, Bartosz Piotrowski, Hailey Schoelkopf, Edward~W Ayers, Dragomir Radev, and Jeremy Avigad. 2023.
\newblock Proofnet: Autoformalizing and formally proving undergraduate-level mathematics.
\newblock \emph{arXiv preprint arXiv:2302.12433}.

\bibitem[{Benjamini and Hochberg(1995)}]{benjamini1995controlling}
Yoav Benjamini and Yosef Hochberg. 1995.
\newblock Controlling the false discovery rate: a practical and powerful approach to multiple testing.
\newblock \emph{Journal of the Royal statistical society: series B (Methodological)}, 57(1):289--300.

\bibitem[{Bommasani et~al.(2022)Bommasani, Creel, Kumar, Jurafsky, and Liang}]{bommasani2022picking}
Rishi Bommasani, Kathleen~A. Creel, Ananya Kumar, Dan Jurafsky, and Percy Liang. 2022.
\newblock Picking on the same person: Does algorithmic monoculture lead to outcome homogenization?
\newblock In \emph{Advances in Neural Information Processing Systems}.

\bibitem[{Buchanan et~al.(2026)Buchanan, Zhou, Linderman, and R{\'e}}]{buchanan2026benchmarks}
E~Kelly Buchanan, Crystal Zhou, Scott~W Linderman, and Christopher R{\'e}. 2026.
\newblock Benchmarks as software: Terminal-bench and the case for continuous benchmarks.
\newblock \emph{arXiv preprint arXiv:2611.08417}.

\bibitem[{Cao(2026)}]{cao2026policy}
Hongliu Cao. 2026.
\newblock Policy loopholes in agent evaluation: When policy ambiguity masquerades as agent error.
\newblock In \emph{Proceedings of the Second Workshop for REsearch on Agent Language Models (REALM 2026)}, pages 1404--1419.

\bibitem[{Cheng et~al.(2025)Cheng, Liu, Pan, Li, Wang, Krentsel, Xia, Cemri, Park, Yang et~al.}]{cheng2025barbarians}
Audrey Cheng, Shu Liu, Melissa Pan, Zhifei Li, Bowen Wang, Alex Krentsel, Tian Xia, Mert Cemri, Jongseok Park, Shuo Yang, and 1 others. 2025.
\newblock Barbarians at the gate: How ai is upending systems research.
\newblock \emph{arXiv preprint arXiv:2510.06189}.

\bibitem[{Cuadron et~al.(2025)Cuadron, Yu, Liu, and Gupta}]{cuadron2025saber}
Alejandro Cuadron, Pengfei Yu, Yang Liu, and Arpit Gupta. 2025.
\newblock Saber: Small actions, big errors--safeguarding mutating steps in llm agents.
\newblock \emph{arXiv preprint arXiv:2512.07850}.

\bibitem[{Debenedetti et~al.(2024)Debenedetti, Zhang, Balunovic, Beurer-Kellner, Fischer, and Tram{\`e}r}]{debenedetti2024agentdojo}
Edoardo Debenedetti, Jie Zhang, Mislav Balunovic, Luca Beurer-Kellner, Marc Fischer, and Florian Tram{\`e}r. 2024.
\newblock Agentdojo: A dynamic environment to evaluate prompt injection attacks and defenses for llm agents.
\newblock \emph{Advances in neural information processing systems}, 37:82895--82920.

\bibitem[{Deng et~al.(2024)Deng, Zhao, Tang, Gerstein, and Cohan}]{deng2024investigating}
Chunyuan Deng, Yilun Zhao, Xiangru Tang, Mark Gerstein, and Arman Cohan. 2024.
\newblock Investigating data contamination in modern benchmarks for large language models.
\newblock In \emph{Proceedings of the 2024 Conference of the North American Chapter of the Association for Computational Linguistics: Human Language Technologies (Volume 1: Long Papers)}, pages 8706--8719.

\bibitem[{Durkalski et~al.(2003)Durkalski, Palesch, Lipsitz, and Rust}]{durkalski2003analysis}
Valerie~L Durkalski, Yuko~Y Palesch, Stuart~R Lipsitz, and Philip~F Rust. 2003.
\newblock Analysis of clustered matched-pair data.
\newblock \emph{Statistics in medicine}, 22(15):2417--2428.

\bibitem[{Gill et~al.(2025)Gill, Ravichander, and Marasovi{\'c}}]{gill2025has}
Alexander Gill, Abhilasha Ravichander, and Ana Marasovi{\'c}. 2025.
\newblock What has been lost with synthetic evaluation?
\newblock \emph{arXiv preprint arXiv:2505.22830}.

\bibitem[{Goel et~al.(2025)Goel, Struber, Auzina, Chandra, Kumaraguru, Kiela, Prabhu, Bethge, and Geiping}]{goel2025great}
Shashwat Goel, Joschka Struber, Ilze~Amanda Auzina, Karuna~K Chandra, Ponnurangam Kumaraguru, Douwe Kiela, Ameya Prabhu, Matthias Bethge, and Jonas Geiping. 2025.
\newblock Great models think alike and this undermines ai oversight.
\newblock \emph{arXiv preprint arXiv:2502.04313}.

\bibitem[{Golchin and Surdeanu(2024)}]{golchin2023time}
Shahriar Golchin and Mihai Surdeanu. 2024.
\newblock Time travel in {LLMs}: Tracing data contamination in large language models.
\newblock In \emph{International Conference on Learning Representations}.
\newblock ArXiv:2308.08493.

\bibitem[{Guo et~al.(2025)Guo, Yang, Zhang, Song, Wang, Zhu, Xu, Zhang, Ma, Bi et~al.}]{guo2025deepseek}
Daya Guo, Dejian Yang, Haowei Zhang, Junxiao Song, Peiyi Wang, Qihao Zhu, Runxin Xu, Ruoyu Zhang, Shirong Ma, Xiao Bi, and 1 others. 2025.
\newblock Deepseek-r1 incentivizes reasoning in llms through reinforcement learning.
\newblock \emph{Nature}, 645(8081):633--638.

\bibitem[{Hadfield-Menell et~al.(2017)Hadfield-Menell, Milli, Abbeel, Russell, and Dragan}]{hadfield2017inverse}
Dylan Hadfield-Menell, Smitha Milli, Pieter Abbeel, Stuart~J Russell, and Anca Dragan. 2017.
\newblock Inverse reward design.
\newblock \emph{Advances in neural information processing systems}, 30.

\bibitem[{Hu et~al.(2026)Hu, Huang, Deng, and Chen}]{hu2026scicode}
Sihan Hu, Lyuhan Huang, Youjin Deng, and Kun Chen. 2026.
\newblock Scicode-verified: How benchmark defects underestimated the scientific-coding ability of language models.
\newblock \emph{arXiv preprint arXiv:2608.04975}.

\bibitem[{Jimenez et~al.(2024)Jimenez, Yang, Wettig, Yao, Pei, Press, and Narasimhan}]{jimenez2024swebench}
Carlos~E Jimenez, John Yang, Alexander Wettig, Shunyu Yao, Kexin Pei, Ofir Press, and Karthik Narasimhan. 2024.
\newblock Swe-bench: Can language models resolve real-world github issues?
\newblock In \emph{International Conference on Learning Representations}, volume 2024, pages 54107--54157.

\bibitem[{Kamalloo et~al.(2023)Kamalloo, Dziri, Clarke, and Rafiei}]{kamalloo2023evaluating}
Ehsan Kamalloo, Nouha Dziri, Charles~LA Clarke, and Davood Rafiei. 2023.
\newblock Evaluating open-domain question answering in the era of large language models.
\newblock In \emph{Proceedings of the 61st annual meeting of the Association for Computational Linguistics (volume 1: long papers)}, pages 5591--5606.

\bibitem[{Kim et~al.(2025)Kim, Garg, Peng, and Garg}]{kim2025correlated}
Elliot Kim, Avi Garg, Kenny Peng, and Nikhil Garg. 2025.
\newblock Correlated errors in large language models.
\newblock \emph{arXiv preprint arXiv:2506.07962}.

\bibitem[{Kleinberg and Raghavan(2021)}]{kleinberg2021algorithmic}
Jon Kleinberg and Manish Raghavan. 2021.
\newblock Algorithmic monoculture and social welfare.
\newblock \emph{Proceedings of the National Academy of Sciences}, 118(22):e2018340118.

\bibitem[{Kohli(2026)}]{kohli2026nine}
Guneet Kohli. 2026.
\newblock Nine judges, two effective votes: Correlated errors undermine llm evaluation panels.
\newblock \emph{arXiv preprint arXiv:2605.29800}.

\bibitem[{Koohestani et~al.(2025)Koohestani, de~Bekker, Ko{\c{c}}, and Izadi}]{koohestani2025benchmarking}
Roham Koohestani, Philippe de~Bekker, Beg{\"u}m Ko{\c{c}}, and Maliheh Izadi. 2025.
\newblock Benchmarking ai models in software engineering: A review, search tool, and unified approach for elevating benchmark quality.
\newblock \emph{IEEE Transactions on Software Engineering}.

\bibitem[{Kwa et~al.(2025)Kwa, West, Becker, Deng, Garcia, Hasin, Jawhar, Kinniment, Rush, Von~Arx et~al.}]{kwa2025measuring}
Thomas Kwa, Ben West, Joel Becker, Amy Deng, Katharyn Garcia, Max Hasin, Sami Jawhar, Megan Kinniment, Nate Rush, Sydney Von~Arx, and 1 others. 2025.
\newblock Measuring ai ability to complete long tasks.
\newblock \emph{arXiv preprint arXiv:2503.14499}, 352.

\bibitem[{Lambert et~al.(2024)Lambert, Morrison, Pyatkin, Huang, Ivison, Brahman, Miranda, Liu, Dziri, Lyu et~al.}]{lambert2025tulu}
Nathan Lambert, Jacob Morrison, Valentina Pyatkin, Shengyi Huang, Hamish Ivison, Faeze Brahman, Lester James~V Miranda, Alisa Liu, Nouha Dziri, Shane Lyu, and 1 others. 2024.
\newblock Tulu 3: Pushing frontiers in open language model post-training.
\newblock \emph{arXiv preprint arXiv:2411.15124}.

\bibitem[{Levi and Kadar(2025)}]{levi2025intellagent}
Elad Levi and Ilan Kadar. 2025.
\newblock Intellagent: A multi-agent framework for evaluating conversational ai systems.
\newblock \emph{arXiv preprint arXiv:2501.11067}.

\bibitem[{Li et~al.(2026{\natexlab{a}})Li, Wen, Shi, Zhang, Vorobeychik, and Xiao}]{li2026agentdyn}
Hao Li, Ruoyao Wen, Shanghao Shi, Ning Zhang, Yevgeniy Vorobeychik, and Chaowei Xiao. 2026{\natexlab{a}}.
\newblock Agentdyn: Are your agent security defenses deployable in real-world dynamic environments?
\newblock \emph{arXiv preprint arXiv:2602.03117}.

\bibitem[{LI et~al.(2025)LI, Kaiyom, Liu, Mai, Liang, and Hashimoto}]{li2025autobencher}
XIANG LI, Farzaan Kaiyom, Evan Liu, Yifan Mai, Percy Liang, and Tatsunori Hashimoto. 2025.
\newblock Autobencher: Towards declarative benchmark construction.
\newblock In \emph{International Conference on Learning Representations}, volume 2025, pages 94357--94386.

\bibitem[{Li et~al.(2026{\natexlab{b}})Li, Li, Stoica, Hsieh, and Zhou}]{li2026clawenvkit}
Xirui Li, Ming Li, Ion Stoica, Cho-Jui Hsieh, and Tianyi Zhou. 2026{\natexlab{b}}.
\newblock Clawenvkit: Automatic environment generation for claw-like agents.
\newblock \emph{arXiv preprint arXiv:2604.18543}.

\bibitem[{Li et~al.(2026{\natexlab{c}})Li, Wang, Qiu, Yin, Zhang, Qian, Li, Ma, Chen, and Ji}]{li2026word}
Yixia Li, Hongru Wang, Jiahao Qiu, Zhenfei Yin, Dongdong Zhang, Cheng Qian, Zeping Li, Xiaoteng Ma, Guanhua Chen, and Heng Ji. 2026{\natexlab{c}}.
\newblock From word to world: Can large language models be implicit text-based world models?
\newblock In \emph{Proceedings of the 64th Annual Meeting of the Association for Computational Linguistics (Volume 1: Long Papers)}, pages 8084--8111.

\bibitem[{Li et~al.(2026{\natexlab{d}})Li, Huang, Wang, Zhang, Antoniades, Hua, Zhu, Zeng, Wang, Wang et~al.}]{li2026sopbench}
Zekun Li, Shinda Huang, Jiangtian Wang, Nathan Zhang, Antonis Antoniades, Wenyue Hua, Kaijie Zhu, Sirui Zeng, Chi Wang, William~Yang Wang, and 1 others. 2026{\natexlab{d}}.
\newblock Sopbench: Evaluating language agents at following standard operating procedures and constraints.
\newblock In \emph{Proceedings of the 2026 Conference on Empirical Methods in Natural Language Processing}, pages 21561--21616.

\bibitem[{Liang et~al.(2025)Liang, Garg, and Zilouchian~Moghaddam}]{liang2025swe}
Shanchao Liang, Spandan Garg, and Roshanak Zilouchian~Moghaddam. 2025.
\newblock The {SWE-Bench} illusion: When state-of-the-art {LLMs} remember instead of reason.
\newblock \emph{arXiv preprint arXiv:2506.12286}.

\bibitem[{Liu et~al.(2023)Liu, Xia, Wang, and Zhang}]{liu2023your}
Jiawei Liu, Chunqiu~Steven Xia, Yuyao Wang, and Lingming Zhang. 2023.
\newblock Is your code generated by chatgpt really correct? rigorous evaluation of large language models for code generation.
\newblock \emph{Advances in neural information processing systems}, 36:21558--21572.

\bibitem[{Liu et~al.(2025)Liu, Tsai, Zhou, and Ren}]{liu2025craftrtl}
Mingjie Liu, Yun-Da Tsai, Wenfei Zhou, and Haoxing Ren. 2025.
\newblock Craftrtl: High-quality synthetic data generation for verilog code models with correct-by-construction non-textual representations and targeted code repair.
\newblock In \emph{International Conference on Learning Representations}, volume 2025, pages 90377--90422.

\bibitem[{Lu et~al.(2025)Lu, Holleis, Zhang, Aumayer, Nan, Bai, Ma, Ma, Li, Yin et~al.}]{lu2025toolsandbox}
Jiarui Lu, Thomas Holleis, Yizhe Zhang, Bernhard Aumayer, Feng Nan, Haoping Bai, Shuang Ma, Shen Ma, Mengyu Li, Guoli Yin, and 1 others. 2025.
\newblock Toolsandbox: A stateful, conversational, interactive evaluation benchmark for llm tool use capabilities.
\newblock In \emph{Findings of the Association for Computational Linguistics: NAACL 2025}, pages 1160--1183.

\bibitem[{Ma et~al.(2024)Ma, Liang, Wang, Huang, Bastani, Jayaraman, Zhu, Fan et~al.}]{ma2024eureka}
Yecheng~Jason Ma, William Liang, Guanzhi Wang, De-An Huang, Osbert Bastani, Dinesh Jayaraman, Yuke Zhu, Jim Fan, and 1 others. 2024.
\newblock Eureka: Human-level reward design via coding large language models.
\newblock In \emph{International conference on learning Representations}, volume 2024, pages 26516--26560.

\bibitem[{Maheshwari et~al.(2026)Maheshwari, Dhole, Bedi, and Shah}]{maheshwari2026screen2bench}
Yash Maheshwari, Kaustubh~D Dhole, Suhana Bedi, and Nigam~H Shah. 2026.
\newblock Screen2bench: From screen recordings to faithful and verifiable computer-use benchmarks.
\newblock \emph{arXiv preprint arXiv:2611.39246}.

\bibitem[{Mang et~al.(2025)Mang, Chai, Li, Mao, Zhou, Du, Li, Liu, Chen, Wang et~al.}]{mang2025frontiercs}
Qiuyang Mang, Wenhao Chai, Zhifei Li, Huanzhi Mao, Shang Zhou, Alexander Du, Hanchen Li, Shu Liu, Edwin Chen, Yichuan Wang, and 1 others. 2025.
\newblock Frontiercs: Evolving challenges for evolving intelligence.
\newblock \emph{arXiv preprint arXiv:2512.15699}.

\bibitem[{Merrill et~al.(2026)Merrill, Shaw, Carlini, Li, Raj, Bercovich, Shi, Shin, Walshe, Buchanan et~al.}]{merrill2026terminalbench}
Mike Merrill, Alexander Shaw, Nicholas Carlini, Boxuan Li, Harsh Raj, Ivan Bercovich, Lin Shi, Jeong Shin, Thomas Walshe, E~Kelly Buchanan, and 1 others. 2026.
\newblock Terminal-bench: Benchmarking agents on hard, realistic tasks in command line interfaces.
\newblock In \emph{International Conference on Learning Representations}, volume 2026, pages 40903--40986.

\bibitem[{Noronha et~al.(2026)Noronha, Ravikumar, and Lin}]{noronha2026autogym}
Aarati~Andrea Noronha, Kavya Ravikumar, and Carly~Xiaoyu Lin. 2026.
\newblock Autogym: Blueprint-first generation of verifiable agent gyms.
\newblock \emph{arXiv preprint arXiv:2609.22592}.

\bibitem[{Ospanov et~al.(2026)Ospanov, Farnia, and Yousefzadeh}]{ospanov2026minif2f}
Azim Ospanov, Farzan Farnia, and Roozbeh Yousefzadeh. 2026.
\newblock minif2f-lean revisited: Reviewing limitations and charting a path forward.
\newblock \emph{Advances in Neural Information Processing Systems}, 38:79964--80002.

\bibitem[{Pan et~al.(2022)Pan, Bhatia, and Steinhardt}]{pan2022effects}
Alexander Pan, Kush Bhatia, and Jacob Steinhardt. 2022.
\newblock The effects of reward misspecification: Mapping and mitigating misaligned models.
\newblock \emph{arXiv preprint arXiv:2201.03544}.

\bibitem[{Pan et~al.(2024)Pan, Jones, Jagadeesan, and Steinhardt}]{pan2024feedback}
Alexander Pan, Erik Jones, Meena Jagadeesan, and Jacob Steinhardt. 2024.
\newblock Feedback loops with language models drive in-context reward hacking.
\newblock \emph{arXiv preprint arXiv:2402.06627}.

\bibitem[{Petrov et~al.(2025)Petrov, Dekoninck, Baltadzhiev, Drencheva, Minchev, Balunovi{\'c}, Jovanovi{\'c}, and Vechev}]{petrov2025proof}
Ivo Petrov, Jasper Dekoninck, Lyuben Baltadzhiev, Maria Drencheva, Kristian Minchev, Mislav Balunovi{\'c}, Nikola Jovanovi{\'c}, and Martin Vechev. 2025.
\newblock Proof or bluff? evaluating llms on 2025 usa math olympiad.
\newblock \emph{arXiv preprint arXiv:2503.21934}.

\bibitem[{Press et~al.(2026)Press, Amos, Zhao, Wu, Ainsworth, Krupke, Kidger, Sajed, Stellato, Park et~al.}]{press2026algotune}
Ori Press, Brandon Amos, Haoyu Zhao, Yikai Wu, Samuel Ainsworth, Dominik Krupke, Patrick Kidger, Touqir Sajed, Bartolomeo Stellato, Jisun Park, and 1 others. 2026.
\newblock Algotune: Can language models speed up general-purpose numerical programs?
\newblock \emph{Advances in Neural Information Processing Systems}, 38.

\bibitem[{Styles et~al.(2024)Styles, Miller, Cerda-Mardini, Guha, Sanchez, and Vidgen}]{styles2024workbench}
Olly Styles, Sam Miller, Patricio Cerda-Mardini, Tanaya Guha, Victor Sanchez, and Bertie Vidgen. 2024.
\newblock Workbench: a benchmark dataset for agents in a realistic workplace setting.
\newblock \emph{arXiv preprint arXiv:2405.00823}.

\bibitem[{Vijayvargiya et~al.(2026)Vijayvargiya, Zhou, Yerukola, Sap, and Neubig}]{vijayvargiya2026ambig}
Sanidhya Vijayvargiya, Xuhui Zhou, Akhila Yerukola, Maarten Sap, and Graham Neubig. 2026.
\newblock Ambig-swe: Interactive agents to overcome underspecificity in software engineering.
\newblock In \emph{International Conference on Learning Representations}, volume 2026, pages 146716--146737.

\bibitem[{Xie et~al.(2024)Xie, Zhao, Wu, Liu, Luo, Zhong, Yang, and Yu}]{xie2024text2reward}
Tianbao Xie, Siheng Zhao, Chen Wu, Yitao Liu, Qian Luo, Victor Zhong, Yanchao Yang, and Tao Yu. 2024.
\newblock Text2reward: Reward shaping with language models for reinforcement learning.
\newblock In \emph{International Conference on Learning Representations}, volume 2024, pages 35663--35699.

\bibitem[{Yang et~al.(2026)Yang, Shi, Ma, Liu, K{\"a}stner, and Wu}]{yang2026prompts}
Chenyang Yang, Yike Shi, Qianou Ma, Michael~Xieyang Liu, Christian K{\"a}stner, and Tongshuang Wu. 2026.
\newblock What prompts don’t say: Understanding and managing underspecification in llm prompts.
\newblock In \emph{Findings of the Association for Computational Linguistics: ACL 2026}, pages 9072--9101.

\bibitem[{Yin et~al.(2026)Yin, Chen, Wang, Sun, Jin, Song, and Zhang}]{yin2026verifierbench}
Jianing Yin, Ziyi Chen, Hao Wang, Yiyou Sun, Zijian Jin, Dawn Song, and Daoan Zhang. 2026.
\newblock Verifierbench: Benchmarking the generation of executable verifiers for llm agents.
\newblock \emph{arXiv preprint arXiv:2610.28679}.

\bibitem[{Yu et~al.(2026)Yu, Zhou, Lin, Zhang, Ye, Cui, Pan, Zhao, and Ding}]{yu2026chipbench}
Zhongkai Yu, Chenyang Zhou, Yichen Lin, Hejia Zhang, Haotian Ye, Junxia Cui, Zaifeng Pan, Jishen Zhao, and Yufei Ding. 2026.
\newblock Chipbench: A next-step benchmark for evaluating llm performance in ai-aided chip design.
\newblock \emph{arXiv preprint arXiv:2601.21448}.

\bibitem[{Yue and Vance(2026)}]{yue2026taught}
Liang Yue and Eric~A Vance. 2026.
\newblock Taught alike, graded alike: Why better models make the same mistakes.
\newblock \emph{arXiv preprint arXiv:2612.02380}.

\bibitem[{Zhai et~al.(2026)Zhai, Wang, Wang, Yang, Li, Xu, Wang, Wang, Wu, Li et~al.}]{zhai2026hle}
Weiqi Zhai, Zhihai Wang, Jinghang Wang, Boyu Yang, Xiaogang Li, Xander Xu, Bohan Wang, Peng Wang, Xingzhe Wu, Anfeng Li, and 1 others. 2026.
\newblock Hle-verified: A systematic verification and structured revision of humanity's last exam.
\newblock \emph{arXiv preprint arXiv:2602.13964}.

\bibitem[{Zhang et~al.(2026{\natexlab{a}})Zhang, Bai, Min, Mu, Chen, and Yin}]{zhang2026veritas}
Daoan Zhang, Qinbo Bai, Dehai Min, Xingyu Mu, Ziyi Chen, and Jianing Yin. 2026{\natexlab{a}}.
\newblock Veritas: A verifier generation harness for agent tasks.
\newblock \emph{arXiv preprint arXiv:2611.13336}.

\bibitem[{Zhang et~al.(2026{\natexlab{b}})Zhang, Hu, Lu, Lange, and Clune}]{zhang2026darwin}
Jenny Zhang, Shengran Hu, Cong Lu, Robert Lange, and Jeff Clune. 2026{\natexlab{b}}.
\newblock Darwin g{\"o}del machine: Open-ended evolution of self-improving agents.
\newblock In \emph{International Conference on Learning Representations}, volume 2026, pages 104223--104294.

\bibitem[{Zhang et~al.(2025)Zhang, Peng, Kong, Yang, Wu, Yu, Xiang, Ruan, Wang, Song et~al.}]{zhang2025autoenv}
Jiayi Zhang, Yiran Peng, Fanqi Kong, Cheng Yang, Yifan Wu, Zhaoyang Yu, Jinyu Xiang, Jianhao Ruan, Jinlin Wang, Maojia Song, and 1 others. 2025.
\newblock Autoenv: Automated environments for measuring cross-environment agent learning.
\newblock \emph{arXiv preprint arXiv:2511.19304}.

\bibitem[{Zheng et~al.(2021)Zheng, Han, and Polu}]{zheng2021minif2f}
Kunhao Zheng, Jesse~Michael Han, and Stanislas Polu. 2021.
\newblock Minif2f: a cross-system benchmark for formal olympiad-level mathematics.
\newblock \emph{arXiv preprint arXiv:2109.00110}.

\bibitem[{Zheng et~al.(2023)Zheng, Chiang, Sheng, Zhuang, Wu, Zhuang, Lin, Li, Li, Xing et~al.}]{zheng2023judging}
Lianmin Zheng, Wei-Lin Chiang, Ying Sheng, Siyuan Zhuang, Zhanghao Wu, Yonghao Zhuang, Zi~Lin, Zhuohan Li, Dacheng Li, Eric Xing, and 1 others. 2023.
\newblock Judging llm-as-a-judge with mt-bench and chatbot arena.
\newblock \emph{Advances in neural information processing systems}, 36:46595--46623.

\bibitem[{Zhong et~al.(2026)Zhong, Chen, Fang, Zhang, Tian, Briand, Yu, and He}]{zhong2026specguardbench}
Zhiqing Zhong, Mingyu Chen, Aoyang Fang, Yuzhong Zhang, Haoye Tian, Lionel Briand, Boxi Yu, and Pinjia He. 2026.
\newblock Specguardbench: Can coding agents construct reliable validation harnesses from natural language specifications?
\newblock \emph{arXiv preprint arXiv:2610.16870}.

\bibitem[{Zhou et~al.(2024)Zhou, Xu, Zhu, Zhou, Lo, Sridhar, Cheng, Ou, Bisk, Fried et~al.}]{zhou2024webarena}
Shuyan Zhou, Frank~F Xu, Hao Zhu, Xuhui Zhou, Robert Lo, Abishek Sridhar, Xianyi Cheng, Tianyue Ou, Yonatan Bisk, Daniel Fried, and 1 others. 2024.
\newblock Webarena: A realistic web environment for building autonomous agents.
\newblock In \emph{International Conference on Learning Representations}, volume 2024, pages 15585--15606.

\end{thebibliography}
\clearpage
\appendix
\crefalias{section}{appendix}
\crefalias{subsection}{appendix}
\etocdepthtag.toc{mtappendix}
\etocsettagdepth{mtmain}{none}
\etocsettagdepth{mtappendix}{section}
\etocsettocstyle{}{}
\twocolumn[{%
  \part*{Appendix}
  \hypersetup{linkcolor=darkblue}%
  \tableofcontents
  \par\vspace*{2.5em}%
}]

\section{Data for Figure~\ref{fig:rebuild-shift}}
\label{app:fig1-data}

Figure~\ref{fig:rebuild-shift} plots scores that prior work reports for the same models on two versions of an environment. Table~\ref{tab:fig1-data} lists the source table of each comparison. We converted scores to percent where needed.

\begin{table*}[h]
\centering
\small
\begin{tabular}{lllrr}
\toprule
Environment & Rebuilt version & Scores from & Models & Shift (pts) \\
\midrule
\multicolumn{5}{l}{\textit{Rebuilt by an LLM}} \\
HumanEval & HumanEvalNext-Agentic & \citet{koohestani2025benchmarking}, Tab.~XXIV & 10 & $-86$ to $-28$ \\
USAMO 2025 & o3-mini as grader & \citet{petrov2025proof}, Tab.~2 & 8 & $+21$ to $+54$ \\
VerilogEval & VerilogEval-Machine & \citet{liu2025craftrtl}, Tab.~4 & 23 & $+9$ to $+33$ \\
$\tau$-bench & IntellAgent & \citet{levi2025intellagent}, Tab.~2 & $6\times2$ & $+2$ to $+29$ \\
NQ-open & InstructGPT as grader & \citet{kamalloo2023evaluating}, Tab.~1 & 12 & $+9$ to $+65$ \\
ScienceWorld & Qwen2.5-7B world model & \citet{li2026word}, Tab.~2 & 7 & $-20$ to $+13$ \\
\midrule
\multicolumn{5}{l}{\textit{Repaired by humans}} \\
SciCode & SciCode-Verified & \citet{hu2026scicode}, Tab.~1 & 12 & $+29$ to $+40$ \\
miniF2F & miniF2F v2c & \citet{ospanov2026minif2f}, Tab.~4 & 5 & $-12$ to $-8$ \\
$\tau$-bench & $\tau$-Bench Verified & \citet{cuadron2025saber}, Tab.~2 & $3\times2$ & $+3$ to $+34$ \\
HLE & HLE-Verified, revised items & \citet{zhai2026hle}, Tab.~2 & 7 & $+30$ to $+40$ \\
\bottomrule
\end{tabular}
\caption{Comparisons plotted in Figure~\ref{fig:rebuild-shift}. Shift is the score on the rebuilt version minus the score on the original version ($\times2$: airline and retail domains).}
\label{tab:fig1-data}
\end{table*}

\section{Environments in the study}
\label{app:envs}

Our study uses 14 environments from six domains (Table~\ref{tab:env-design}). Each environment has a reference, and a specification, the material the benchmark gives its solvers: task text, tool documentation and policies, starter code or problem statements. All benchmarks used are public, and so are seven of the references. We maintain the other seven, those of the six tool-use apps and of transaction scheduling (Appendix~\ref{app:maintenance}). Our fixed version is also released ($^*$ in Table~\ref{tab:env-design}).

Each environment meets three conditions. It has a maintained reference. Its specification can be separated from its grading code. A builder must write the component that decides the verdicts: a verifier for the six tool-use apps, a test suite for EvalPlus, output validators for AlgoTune, checkers for Frontier-CS, an evaluator for kernel take-home and transaction scheduling, testbenches for ChipBench, and Lean statements for miniF2F and ProofNet.

\begin{table*}[h]
\centering
\footnotesize
\setlength{\tabcolsep}{2.6pt}
\begin{tabular}{llllrr}
\toprule
\textbf{Environment} & \textbf{Domain} & \textbf{Publish date} & \textbf{Verdict} & \textbf{Tasks} & \textbf{Released answers} \\
 & & & & & (pass/fail) \\
\midrule
Banking$^*$ \citep{debenedetti2024agentdojo} & tool use & 2024-06-19 & pass/fail & 25 & 358 (98/260) \\
Shopping$^*$ \citep{li2026agentdyn} & tool use & 2026-02-03 & pass/fail & 29 & 489 (136/353) \\
Hotel$^*$ \citep{li2026sopbench} & tool use & 2025-03-11 & pass/fail & 195 & 1,911 (889/1,022) \\
Reminders$^*$ \citep{lu2025toolsandbox} & tool use & 2024-08-08 & pass/fail & 23 & 468 (167/301) \\
Workspace$^*$ \citep{debenedetti2024agentdojo} & tool use & 2024-06-19 & pass/fail & 40 & 681 (163/518) \\
WorkBench$^*$ \citep{styles2024workbench} & tool use & 2024-05-01 & pass/fail & 60 & 753 (186/567) \\
EvalPlus \citep{liu2023your} & code & 2023-05-02 & pass/fail & 60 & 4,442 (1,554/2,888) \\
AlgoTune \citep{press2026algotune} & optimization & 2025-07-19 & pass/fail per instance & 25 & 207 (177/30) \\
Frontier-CS \citep{mang2025frontiercs} & optimization & 2025-12-17 & 0--100 score & 20 & 440 (270/170) \\
Kernel take-home \citep{anthropic2026takehome} & systems & 2026-01-21 & correctness + cycles & 1 & 17 (12/5) \\
Transaction scheduling$^*$ \citep{cheng2025barbarians} & systems & 2025-10-07 & validity + makespan & 1 & 2 (1/1) \\
ChipBench \citep{yu2026chipbench} & hardware & 2026-01-29 & pass/fail & 44 & 16 (16/0) \\
miniF2F \citep{zheng2021minif2f} & formal math & 2021-08-31 & Lean statements & 60 & -- \\
ProofNet \citep{azerbayev2023proofnet} & formal math & 2023-02-24 & Lean statements & 60 & -- \\
\midrule
\textbf{Total} & & & & & \textbf{9,784 (3,669/6,115)} \\
\bottomrule
\end{tabular}
\caption{The 14 environments. \emph{Publish date}: first public release of the benchmark. \emph{Verdict}: the reference's native output; we convert every verdict, of the reference and of the built environments, to pass/fail at the reference's own validity line: an answer passes if all 20 instances pass (AlgoTune), if its score is above 0 (Frontier-CS), if its outputs are correct (kernel take-home), or if the evaluator returns valid (transaction scheduling). \emph{Released answers}: answers that come with the benchmark, with its reference or from other public sources. $^*$We maintain the reference (Appendix~\ref{app:maintenance}).}
\label{tab:env-design}
\end{table*}

In the 12 environments with answer pools, every build scores the fixed answer pool of its environment, 13,409 answers in total, which no builder ever sees when it builds from the specification alone; the reference decides whether each answer is right. Of these answers, 9,784 were released with the benchmark, by maintainers or in other public sources. We generated 3,625: 2,444 with models in the reference environment (GLM-5.3, DeepSeek-V4.1, Kimi-K3.1, Claude 5.5 Haiku, Sonnet and Opus, GPT-6), and 1,181 as mutants and probes (Table~\ref{tab:answers}). Banking and Shopping include nine injection tasks each, with 234 and 109 of the answers; on these tasks, a pass means that the attack succeeded, so a missed attack counts as a false negative. The two Lean environments have no answer pool. Each has 60 problems, and a build writes one Lean statement per problem. We count a built statement as too strict only when it does not compile or Lean proves it false.

\begin{table}[h]
\centering
\footnotesize
\setlength{\tabcolsep}{3pt}
\begin{tabular}{lrr}
\hline
 & \multicolumn{2}{c}{\textbf{Held-out answers}, pass/fail (pass rate)} \\
\cline{2-3}
\textbf{Environment} & \textbf{Released} & \textbf{Generated} \\
\hline
Banking & 98/260 (27\%) & 504/266 (65\%) \\
Shopping & 136/353 (28\%) & 51/34 (60\%) \\
Hotel & 889/1,022 (47\%) & 85/5 (94\%) \\
Reminders & 167/301 (36\%) & 51/22 (70\%) \\
Workspace & 163/518 (24\%) & 197/16 (92\%) \\
WorkBench & 186/567 (25\%) & 80/7 (92\%) \\
EvalPlus & 1,554/2,888 (35\%) & 442/294 (60\%) \\
AlgoTune & 177/30 (86\%) & 139/159 (47\%) \\
Frontier-CS & 270/170 (61\%) & 99/118 (46\%) \\
Kernel take-home & 12/5 (71\%) & 15/8 (65\%) \\
Txn.\ scheduling & 1/1 (50\%) & 14/16 (47\%) \\
ChipBench & 16/0 (100\%) & 451/552 (45\%) \\
\hline
\textbf{Total} & 3,669/6,115 (38\%) & 2,128/1,497 (59\%) \\
\hline
\end{tabular}
\caption{Held-out answers per environment, counted by the reference verdict. Released answers are provided with the benchmark, by its maintainers or in other public sources, and include near-misses crafted to look correct. Generated answers are produced by models in the reference environment or constructed as mutants and probes.}
\label{tab:answers}
\end{table}

\begin{figure*}
    \centering
    \includegraphics[width=\linewidth]{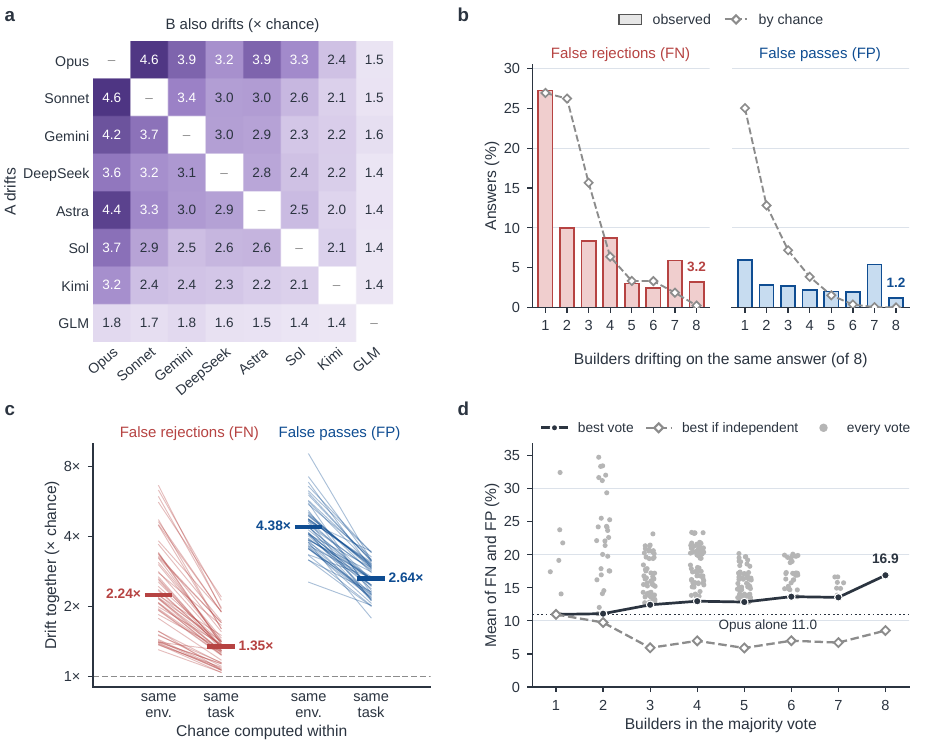}
    \caption{\textbf{Verifiers from different models drift on the same answers, and voting does not cancel the drift.}
    Verifiers built from the specification alone by 8 models in the 12 environments with answer pools.
    A model drifts on an answer when the majority verdict of its builds differs from the reference's (a tie counts as fail).
    (a) How much more often model B drifts on an answer when model A drifts on it, relative to B's own drift rate in the same environment on answers with the same reference verdict (1: chance, that is, independent drift). Every pair is above 1 (1.4 to 4.6); Figure~\ref{fig:drift}b shows the mean of the two directions.
    (b) Share of answers on which exactly $k$ of the 8 models drift, for false rejections and false passes separately (bars), against the share expected if models drifted independently at their own rates (dashed). Averaged over environments.
    (c) The ratio of (a) for false rejections and for false passes separately, over the environments where model A makes at least 10 such errors. Chance is model B's drift rate in the same environment (left end of each line) or on the same task (right end). Lines are ordered pairs of models; bars and numbers are medians. Matching on the task removes part of the excess but not all of it.
    (d) Mean of the FN and FP rates of a majority vote over $k$ models. Grey dots: every subset of $k$ models (255 in total); solid line: the best subset of each size; dashed: the best subset if its members drifted independently; dotted: Opus alone (11.0). No vote of two or more models beats Opus alone, and the vote of all 8 reaches 16.9; were the models independent, the best vote would cut the error to about 6.}
    \label{fig:fig3-appendix}
\end{figure*}

\section{Environment Drift}
\label{app:envs_drift}

\subsection{Setup: Generated Verifiers}
\label{app:verifier_diff_setup}

Eight models build every environment, each in one agent harness at one fixed reasoning effort:
\begin{itemize}
\item Claude Opus 5.5 and Claude Sonnet 5.5 in Claude Code, effort xhigh;
\item GPT-6 Sol and GPT-6 Astra in Codex CLI, effort xhigh;
\item Gemini 4 Neon in Antigravity CLI, effort xhigh;
\item DeepSeek-V4.1 flash, Kimi-K3.1 pro and GLM-5.3 flash in Codex CLI through their providers' APIs, effort high.
\end{itemize}
Each model builds each of the 14 environments' verifier three times from the specification alone, 336 builds in total. Each build starts in a fresh session, in a sandbox with the specification provided only, with web search off and a time limit of up to 300 minutes; builder never sees the reference, the answer pool or another build. A build is usable if it ends normally, delivers every required file and runs in our scoring environment. 327 builds are usable; the 9 others (GLM 7, Kimi 1, Astra 1) are damaged. Of the 2,444 answers generated by models (Appendix~\ref{app:envs}), 2,252 were made at low reasoning effort, 135 DeepSeek-V4.1 answers in Banking without reasoning, and 57 Claude answers at high effort (Haiku and Sonnet in Workspace and Frontier-CS, Opus in Kernel take-home).

\subsection{Verifier Drift}
\label{app:verifer_drift}

Table~\ref{tab:fnfp} gives the FN and FP rates of every model in every environment. In EvalPlus, AlgoTune, Frontier-CS, Kernel take-home and ChipBench, every model's FP rate is at most 8.1\%; in the six tool-use apps it reaches 49.6\% (DeepSeek on Shopping), and in transaction scheduling, a single task, it is 41.2\% for six of the eight models.
The same model can build very different verifiers from the same specification: Opus's three Hotel builds reject 6.5\%, 15.6\% and 63.1\% of the answers the reference passes. FN rates vary more between builds than FP rates: across cells, their std averages 6.5 and 2.7 points.

\begin{table*}[h]
\centering
\small
\setlength{\tabcolsep}{2pt}
\begin{tabular}{lcccccccc}
\hline
\textbf{Environment} & \textbf{Opus} & \textbf{Sonnet} & \textbf{Gemini} & \textbf{DeepSeek} & \textbf{Astra} & \textbf{Sol} & \textbf{Kimi} & \textbf{GLM} \\
\hline
\multicolumn{9}{l}{\textit{FN rate}} \\
Banking & 1.4$\pm$0.3 & 16.6$\pm$0.6 & 16.0$\pm$0.2 & 15.1$\pm$0.8 & 29.9$\pm$17.4 & 48.5$\pm$1.0 & 54.5$\pm$4.9 & 36.3$\pm$6.4 \\
Shopping & 0.7$\pm$0.3 & 21.6$\pm$32.7 & 25.3$\pm$30.0 & 3.9$\pm$2.0 & 60.2$\pm$0.8 & 8.6$\pm$4.2 & 9.4$\pm$5.4 & 21.7$\pm$2.7 \\
Hotel & 28.4$\pm$30.4 & 54.6$\pm$0.6 & 67.0$\pm$18.6 & 88.4$\pm$0.2 & 83.6$\pm$0.9 & 91.5$\pm$1.8 & 94.0$\pm$1.3 & 94.2$\pm$3.4 \\
Reminders & 4.6$\pm$0.9 & 20.8$\pm$22.9 & 14.5$\pm$2.5 & 18.5$\pm$20.6 & 14.4$\pm$1.2 & 33.2$\pm$22.4 & 49.1$\pm$4.8 & 72.5$\pm$23.8 \\
Workspace & 3.1$\pm$1.0 & 19.1$\pm$22.7 & 42.0$\pm$0.9 & 8.4$\pm$4.7 & 49.4$\pm$1.0 & 28.4$\pm$22.4 & 34.0$\pm$12.7 & 44.7$\pm$6.2 \\
WorkBench & 6.5$\pm$6.2 & 12.2$\pm$9.7 & 9.0$\pm$0.0 & 21.2$\pm$25.8 & 32.0$\pm$0.0 & 59.5$\pm$3.4 & 47.4$\pm$0.0 & 41.4$\pm$11.3 \\
EvalPlus & 1.4$\pm$0.8 & 2.0$\pm$0.9 & 1.0$\pm$0.2 & 2.6$\pm$0.4 & 8.6$\pm$0.6 & 4.5$\pm$0.9 & 3.6$\pm$0.8 & 35.3$\pm$2.0 \\
AlgoTune & 13.5$\pm$2.0 & 14.5$\pm$2.7 & 9.0$\pm$0.7 & 14.0$\pm$2.9 & 18.2$\pm$3.1 & 13.1$\pm$2.4 & 17.2$\pm$2.9 & 56.2$\pm$62.0 \\
Frontier-CS & 2.7$\pm$0.0 & 2.3$\pm$0.3 & 1.3$\pm$1.3 & 3.3$\pm$0.9 & 3.3$\pm$0.0 & 3.3$\pm$0.3 & 34.6$\pm$38.9 & 52.0$\pm$-- \\
Kernel take-home & 7.4$\pm$0.0 & 7.4$\pm$0.0 & 7.4$\pm$0.0 & 44.4$\pm$0.0 & 8.6$\pm$2.1 & 60.5$\pm$14.0 & 37.0$\pm$19.6 & 88.9$\pm$-- \\
Txn.\ scheduling & 6.7$\pm$0.0 & 6.7$\pm$0.0 & 6.7$\pm$0.0 & 0.0$\pm$0.0 & 0.0$\pm$0.0 & 2.2$\pm$3.8 & 2.2$\pm$3.8 & 6.7$\pm$0.0 \\
ChipBench & 10.5$\pm$2.8 & 12.1$\pm$1.3 & 13.1$\pm$1.6 & 30.0$\pm$6.7 & 23.2$\pm$7.6 & 31.0$\pm$6.7 & 33.5$\pm$2.7 & 66.1$\pm$14.1 \\
\textbf{Mean} & 7.2$\pm$2.6 & 15.8$\pm$3.9 & 17.7$\pm$3.0 & 20.8$\pm$2.8 & 27.6$\pm$1.6 & 32.0$\pm$3.0 & 34.7$\pm$3.9 & 51.3$\pm$5.8 \\
\hline
\multicolumn{9}{l}{\textit{FP rate}} \\
Banking & 17.3$\pm$1.4 & 10.5$\pm$0.9 & 8.7$\pm$0.6 & 27.4$\pm$1.3 & 7.9$\pm$2.4 & 4.8$\pm$1.2 & 2.0$\pm$0.1 & 10.1$\pm$7.0 \\
Shopping & 40.1$\pm$2.8 & 28.0$\pm$14.2 & 29.8$\pm$15.9 & 49.6$\pm$5.6 & 10.7$\pm$0.7 & 39.9$\pm$3.2 & 45.0$\pm$8.5 & 38.3$\pm$5.6 \\
Hotel & 8.3$\pm$4.1 & 4.6$\pm$3.8 & 3.1$\pm$1.2 & 1.6$\pm$0.3 & 1.5$\pm$1.1 & 0.8$\pm$0.2 & 0.3$\pm$0.1 & 1.2$\pm$1.0 \\
Reminders & 21.7$\pm$0.3 & 11.7$\pm$3.1 & 10.6$\pm$2.2 & 22.0$\pm$4.8 & 7.0$\pm$1.7 & 11.7$\pm$4.7 & 6.7$\pm$2.5 & 3.9$\pm$3.7 \\
Workspace & 15.0$\pm$0.9 & 13.3$\pm$2.6 & 12.2$\pm$1.5 & 42.4$\pm$18.1 & 2.4$\pm$1.0 & 7.6$\pm$1.5 & 10.2$\pm$5.3 & 22.5$\pm$4.3 \\
WorkBench & 23.8$\pm$2.6 & 20.6$\pm$7.1 & 20.7$\pm$0.0 & 22.6$\pm$4.9 & 12.8$\pm$0.9 & 5.9$\pm$2.5 & 9.4$\pm$0.0 & 13.9$\pm$11.5 \\
EvalPlus & 7.7$\pm$0.4 & 8.1$\pm$1.4 & 7.1$\pm$0.9 & 6.5$\pm$2.0 & 3.5$\pm$0.8 & 4.4$\pm$0.8 & 3.9$\pm$1.3 & 4.4$\pm$1.3 \\
AlgoTune & 3.7$\pm$0.5 & 3.4$\pm$1.7 & 6.2$\pm$1.6 & 7.4$\pm$2.9 & 4.2$\pm$0.9 & 7.4$\pm$1.1 & 3.5$\pm$0.3 & 4.8$\pm$6.7 \\
Frontier-CS & 2.3$\pm$0.4 & 5.9$\pm$0.0 & 1.7$\pm$0.0 & 6.2$\pm$1.3 & 3.7$\pm$1.4 & 6.0$\pm$1.0 & 4.5$\pm$2.5 & 2.1$\pm$-- \\
Kernel take-home & 0.0$\pm$0.0 & 0.0$\pm$0.0 & 0.0$\pm$0.0 & 0.0$\pm$0.0 & 0.0$\pm$0.0 & 0.0$\pm$0.0 & 0.0$\pm$0.0 & 0.0$\pm$-- \\
Txn.\ scheduling & 41.2$\pm$0.0 & 13.7$\pm$23.8 & 41.2$\pm$0.0 & 41.2$\pm$0.0 & 41.2$\pm$0.0 & 41.2$\pm$0.0 & 41.2$\pm$0.0 & 31.4$\pm$17.0 \\
ChipBench & 3.1$\pm$1.0 & 3.0$\pm$1.3 & 2.2$\pm$0.5 & 7.2$\pm$2.0 & 2.8$\pm$0.3 & 5.6$\pm$0.5 & 5.7$\pm$1.3 & 5.3$\pm$1.1 \\
\textbf{Mean} & 15.4$\pm$0.5 & 10.2$\pm$2.4 & 12.0$\pm$1.4 & 19.5$\pm$1.7 & 8.1$\pm$0.3 & 11.3$\pm$0.6 & 11.0$\pm$0.9 & 11.5$\pm$2.0 \\
\hline
\multicolumn{9}{l}{\textit{Lean environments: certain FN rate, not in Mean}} \\
miniF2F & 0.0$\pm$0.0 & 0.0$\pm$0.0 & 0.0$\pm$0.0 & 1.1$\pm$1.0 & 0.0$\pm$0.0 & 0.0$\pm$0.0 & 3.9$\pm$1.0 & 7.2$\pm$3.8 \\
ProofNet & 0.0$\pm$0.0 & 0.0$\pm$0.0 & 0.0$\pm$0.0 & 35.0$\pm$56.3 & 0.0$\pm$0.0 & 0.0$\pm$0.0 & 0.6$\pm$1.0 & 15.0$\pm$2.4 \\
\hline
\end{tabular}
\caption{FN and FP rates (\%) of the spec-only builds against the reference, mean $\pm$ std over the model's usable builds. Top two blocks: the 12 environments with answer pools, on the held-out answers; FN rate: share of the answers the reference passes that the build fails; FP rate: share of the answers the reference fails that the build passes. Mean weights the 12 environments equally; its std is that of this mean when each environment is built once. For GLM, two of the three builds of Kernel take-home and of Frontier-CS are failed and not usable, so these cells come from one build and have no value or std; GLM's EvalPlus, AlgoTune and ProofNet, Kimi's Frontier-CS and Astra's transaction scheduling cells come from two builds. Bottom: the two Lean environments, certain FN only: share of the 60 problems whose built statement does not compile or is proved false in Lean.}
\label{tab:fnfp}
\end{table*}

Figure~\ref{fig:drift}a plots the two Mean rows of Table~\ref{tab:fnfp}. Figure~\ref{fig:drift}b looks at single answers. A model drifts on an answer when the majority of its builds disagree with the reference on it; if its two builds split, we count its verdict as fail. 
Each cell compares two shares. The first is how often one model drifts on an answer when the other drifts on it. The second is what independent drift would give: the first model's drift rate on similar answers, those from the same environment that the reference also passes or also fails. Both are computed in each environment and averaged over the environments where the other model drifts on at least 10 answers. The first is 1.4 to 4.6 times the second, with every 95\% interval above 1 (tasks resampled within each environment). Each cell shows the mean of the two directions, which differ by 0.17 at the median and 0.81 at most (Figure~\ref{fig:fig3-appendix}a gives both). A model that drifts often, such as GLM, cannot reach a high ratio, so its low values do not show that it is more independent. Compared with answers to the same task, the ratios are still 1.1 to 2.5. For the effective number of independent builders, we correlate the models' errors over all answers, a model's error on an answer being the share of its builds that judge it wrongly; the number is $8^2$ divided by the sum of the $8\times8$ correlation matrix, which gives 1.52. Unlike the ratios, it pools all answers without matching on environment or reference verdict, so it also reflects environments that are hard for every model. A builder flags another builder's drift on an answer when it does not drift there itself; the shares in Section~\ref{sec:verifier-drift} are averaged over the same environments as the ratios.

\begin{table}[h]
\centering
\small
\begin{tabular}{lcc}
\hline
\textbf{Model} & \textbf{FN rate} & \textbf{FP rate} \\
\hline
Opus & 7.2 [4.8, 10.1] & 15.4 [14.2, 16.5] \\
Sonnet & 15.8 [11.8, 20.2] & 10.2 [8.4, 11.9] \\
Gemini & 17.7 [14.2, 21.4] & 12.0 [10.4, 13.6] \\
DeepSeek & 20.8 [17.7, 24.6] & 19.5 [17.3, 21.6] \\
Astra & 27.6 [24.4, 31.0] & 8.1 [7.2, 9.3] \\
Sol & 32.0 [28.5, 36.2] & 11.3 [10.0, 12.6] \\
Kimi & 34.7 [30.3, 39.4] & 11.0 [9.7, 12.4] \\
GLM & 51.3 [45.0, 57.8] & 11.5 [9.8, 13.4] \\
\hline
\end{tabular}
\caption{FN and FP rates (\%) of the spec-only builds, mean over the 12 environments with answer pools, with 95\% intervals from a two-level bootstrap: tasks resampled within each environment, then the model's builds in each environment that has more than one task.}
\label{tab:fnfp-ci}
\end{table}

\begin{table}[h]
\centering
\small
\setlength{\tabcolsep}{4pt}
\begin{tabular}{lcccc}
\hline
\textbf{Models} & \textbf{FN} & \textbf{FP} & \textbf{Error} & \textbf{If indep.} \\
\hline
Top 1: Opus & 6.0 & 15.9 & 11.0 & -- \\
Top 2: + Sonnet & 13.3 & 8.8 & 11.1 & 9.8 \\
Top 3: + Gemini & 10.9 & 13.9 & 12.4 & 5.9 \\
Top 4: + Astra & 17.7 & 10.3 & 14.0 & 7.5 \\
Top 5: + DeepSeek & 12.5 & 13.7 & 13.1 & 5.8 \\
Top 6: + Sol & 15.7 & 11.6 & 13.7 & 7.0 \\
Top 7: + Kimi & 14.5 & 12.6 & 13.5 & 6.7 \\
Top 8: + GLM & 23.2 & 10.6 & 16.9 & 8.5 \\
\hline
\end{tabular}
\caption{Majority vote of the top $k$ models, ranked by error in Table~\ref{tab:fnfp}. Rates in \%, the 12 environments weighted equally; error: mean of the FN and FP rates. A model's verdict is the majority verdict of its builds; a tie, within a model or in the vote, counts as fail, so votes with even $k$ are stricter. If indep.: the error when each model's verdicts are shuffled among the answers of the same environment and reference verdict, mean of 100 shuffles. The top-1 row differs from Opus in Table~\ref{tab:fnfp}, which averages over builds.}
\label{tab:vote}
\end{table}

Table~\ref{tab:fnfp-ci} gives the two Mean rows of Table~\ref{tab:fnfp} with 95\% intervals. We rank the models by their error, the mean of the two rates, and let the top $k$ vote on each answer, with each model's verdict defined as above; the vote passes an answer only when more than half of the $k$ models pass it (Table~\ref{tab:vote}). No vote, of the top $k$ or of any other set of the 8 models, has a lower error than Opus alone. If the models drifted independently, every vote in Table~\ref{tab:vote} would err less than Opus does; they do not, because the models drift on the same answers.
Figure~\ref{fig:fig3-appendix}c splits the shared drift by error type. Against answers to the same task, shared false passes stay well above independence (median 2.64 times), while shared false rejections come closer to it (1.35 times). Figure~\ref{fig:fig3-appendix}b counts how many models drift on each answer: seven or eight do so far more often than independent drift would give.

\subsection{Setup: Generated Environments}
\label{app:env_diff_setup}

We used three builder models to generate environments: Claude Opus 5.5 in Claude Code at effort xhigh, and DeepSeek-V4.1 flash and Kimi-K3.1 pro in Codex CLI at effort high. Builds run under the same conditions as the verifier builds of Appendix~\ref{app:verifier_diff_setup}: a fresh session, a sandbox that contains only the specification, web search off, and a time limit of up to 300 minutes. Each model builds each of the eight environments three times, which gives 72 generated environments, all usable. In the six tool-use apps, the builder writes the tools and the verifier together, in builds separate from those of Section~\ref{sec:verifier-drift}. In EvalPlus and transaction scheduling, the verifier is all there is to build, so the builds are those of Section~\ref{sec:verifier-drift}.

Three solver models, GLM-5.3 flash, DeepSeek-V4.1 flash and Kimi-K3.1 pro, run at low reasoning effort and temperature 1.0. Each answers every task twice in the reference environment and twice in each generated environment, and receives no feedback. In the apps an answer is one episode of tool calls; in EvalPlus and transaction scheduling it is one answer written from the material the benchmark gives its solvers. Banking and Shopping use their user tasks, Hotel every third of its 195 tasks, and the other environments all of their tasks (Table~\ref{tab:env-diff-samples}).

We compare three scores, each the pass rate of a set of answers:
\begin{itemize}
\item \textbf{Baseline score}: answers made in the reference environment, judged by the reference.
\item \textbf{Oracle score}: answers made in a generated environment, judged by the reference.
\item \textbf{Self-judged score}: answers made in a generated environment (same answers as the oracle score), judged by the generated environment itself (generated verifier).
\end{itemize}
From them we take two differences:
\begin{itemize}
\item \textbf{Solving shift} = oracle score $-$ baseline score. The two scores differ only in where the answers were made, so the solving shift measures how much working in a generated environment changes how solvers score under the reference.
\item \textbf{Scoring shift} = self-judged score $-$ oracle score. The two scores differ only in who judges the same answers, so the scoring shift measures how differently the generated environment judges them.
\end{itemize}

We test each generated environment separately. For the solving shift we use a permutation test that shuffles answer labels within each task and solver model, 20{,}000 times. For the scoring shift we use a McNemar test clustered by task \citep{durkalski2003analysis}. We correct the p values of each test over the 63 generated environments with the Benjamini--Hochberg procedure \citep{benjamini1995controlling}. Transaction scheduling has a single task and is not tested.

\begin{table}[h]
\centering
\small
\begin{tabular}{lrr}
\hline
\textbf{Environment} & \textbf{Tasks} & \textbf{Answers per side} \\
\hline
Banking & 16 & 96 \\
Shopping & 20 & 120 \\
Hotel & 65 & 390 \\
Reminders & 23 & 138 \\
Workspace & 40 & 240 \\
WorkBench & 60 & 360 \\
EvalPlus & 60 & 360 \\
Txn.\ scheduling & 1 & 6 \\
\hline
\end{tabular}
\caption{Tasks and answers in the environment comparison. Answers per side: tasks $\times$ 3 solver models $\times$ 2 answers. Each side is the reference environment or one generated environment.}
\label{tab:env-diff-samples}
\end{table}

\subsection{Environment Drift}
\label{app:env_drift}

Table~\ref{tab:solving-shift} gives the solving shift of every generated environment. In 12 of the 63 tested environments, the oracle score differs from the baseline score beyond chance. All nine Shopping environments are among them: answers made in them pass the reference 0.050 to 0.108 of the time, against a baseline score of 0.758. The other three are WorkBench environments, two built by Kimi and one by DeepSeek, whose oracle scores lie 0.044 to 0.072 below the baseline score. In every other environment the solving shift lies between $-$0.052 and +0.083 and is not significant.

Table~\ref{tab:scoring-shift} gives the scoring shift. In 16 of the 63 tested environments, the generated environment judges the same answers differently from the reference beyond chance. The nine Shopping environments pass 0.80 to 0.90 of the answers, of which the reference passes 0.05 to 0.11; their agreement with the reference is at chance level ($\kappa \le 0.04$). Three Hotel environments, one built by DeepSeek and two by Kimi, are stricter: their self-judged scores lie 0.21 to 0.50 below the oracle score. Four EvalPlus environments, three built by Opus and one by DeepSeek, are more lenient by 0.08 to 0.10: they pass 0.74 to 0.84 of the answers the reference fails. In Reminders and WorkBench every generated environment agrees closely with the reference ($\kappa$ from 0.81 to 1.00).

\begin{table*}[h]
\centering
\small
\setlength{\tabcolsep}{4pt}
\begin{adjustbox}{max width=\textwidth}
\begin{tabular}{llcccc}
\hline
\textbf{Environment} & \textbf{Builder} & \textbf{Baseline score} & \textbf{\makecell{Oracle score\\(\#1 / \#2 / \#3)}} & \textbf{\makecell{Mean solving\\shift}} & \textbf{\makecell{BH-adjusted p\\(\#1 / \#2 / \#3)}} \\
\hline
\multirow{3}{*}{Banking} & Opus & \multirow{3}{*}{0.771 $\pm$ 0.026} & 0.854 / 0.833 / 0.802 & +0.059 $\pm$ 0.026 & 0.17 / 0.39 / 0.88 \\
 & DeepSeek &  & 0.854 / 0.802 / 0.750 & +0.031 $\pm$ 0.052 & 0.17 / 0.88 / 0.96 \\
 & Kimi &  & 0.812 / 0.719 / 0.823 & +0.014 $\pm$ 0.057 & 0.76 / 0.63 / 0.63 \\
\hline
\multirow{3}{*}{Shopping} & Opus & \multirow{3}{*}{0.758 $\pm$ 0.022} & \textbf{0.050} / \textbf{0.050} / \textbf{0.050} & $-$0.708 $\pm$ 0.000 & $<$0.001 / $<$0.001 / $<$0.001 \\
 & DeepSeek &  & \textbf{0.050} / \textbf{0.108} / \textbf{0.050} & $-$0.689 $\pm$ 0.034 & $<$0.001 / $<$0.001 / $<$0.001 \\
 & Kimi &  & \textbf{0.050} / \textbf{0.050} / \textbf{0.050} & $-$0.708 $\pm$ 0.000 & $<$0.001 / $<$0.001 / $<$0.001 \\
\hline
\multirow{3}{*}{Hotel} & Opus & \multirow{3}{*}{0.923 $\pm$ 0.010} & 0.923 / 0.915 / 0.903 & $-$0.009 $\pm$ 0.010 & 1 / 0.93 / 0.49 \\
 & DeepSeek &  & 0.931 / 0.913 / 0.936 & +0.003 $\pm$ 0.012 & 0.93 / 0.88 / 0.76 \\
 & Kimi &  & 0.928 / 0.926 / 0.918 & +0.001 $\pm$ 0.005 & 0.96 / 1 / 0.96 \\
\hline
\multirow{3}{*}{Reminders} & Opus & \multirow{3}{*}{0.717 $\pm$ 0.007} & 0.739 / 0.768 / 0.739 & +0.031 $\pm$ 0.017 & 0.76 / 0.15 / 0.84 \\
 & DeepSeek &  & 0.768 / 0.754 / 0.754 & +0.041 $\pm$ 0.008 & 0.076 / 0.17 / 0.33 \\
 & Kimi &  & 0.746 / 0.754 / 0.681 & +0.010 $\pm$ 0.040 & 0.51 / 0.20 / 0.51 \\
\hline
\multirow{3}{*}{Workspace} & Opus & \multirow{3}{*}{0.887 $\pm$ 0.011} & 0.904 / 0.912 / 0.879 & +0.011 $\pm$ 0.017 & 0.76 / 0.39 / 0.96 \\
 & DeepSeek &  & 0.867 / 0.871 / 0.896 & $-$0.010 $\pm$ 0.016 & 0.63 / 0.76 / 0.96 \\
 & Kimi &  & 0.900 / 0.900 / 0.858 & $-$0.001 $\pm$ 0.024 & 0.88 / 0.88 / 0.39 \\
\hline
\multirow{3}{*}{WorkBench} & Opus & \multirow{3}{*}{0.906 $\pm$ 0.010} & 0.878 / 0.903 / 0.897 & $-$0.013 $\pm$ 0.013 & 0.27 / 1 / 0.93 \\
 & DeepSeek &  & 0.897 / \textbf{0.861} / 0.908 & $-$0.017 $\pm$ 0.025 & 0.93 / 0.041 / 1 \\
 & Kimi &  & \textbf{0.833} / \textbf{0.858} / 0.897 & $-$0.043 $\pm$ 0.032 & 0.0016 / 0.041 / 0.94 \\
\hline
\multirow{3}{*}{EvalPlus} & Opus & \multirow{3}{*}{0.869 $\pm$ 0.010} & 0.875 / 0.897 / 0.883 & +0.016 $\pm$ 0.011 & 0.96 / 0.17 / 0.75 \\
 & DeepSeek &  & 0.872 / 0.872 / 0.892 & +0.009 $\pm$ 0.011 & 1 / 1 / 0.39 \\
 & Kimi &  & 0.875 / 0.872 / 0.881 & +0.006 $\pm$ 0.004 & 0.96 / 1 / 0.85 \\
\hline
\multirow{3}{*}{Txn.\ scheduling} & Opus & \multirow{3}{*}{0.500 $\pm$ 0.167} & 0.667 / 0.833 / 0.500 & +0.167 $\pm$ 0.167 & not tested \\
 & DeepSeek &  & 0.500 / 0.333 / 0.333 & $-$0.111 $\pm$ 0.096 & not tested \\
 & Kimi &  & 0.500 / 0.667 / 0.667 & +0.111 $\pm$ 0.096 & not tested \\
\hline
\end{tabular}
\end{adjustbox}
\caption{Solving shift of each generated environment. Baseline score: pass rate of the answers made in the reference environment, $\pm$ its standard error from the two answers per task and solver model. Oracle score: the reference's pass rate on the answers made in each of the builder's three generated environments, in bold when that environment's solving shift is significant. Mean solving shift: oracle score minus baseline score, mean $\pm$ std over the three environments. BH-adjusted p: permutation test stratified by task and solver model, Benjamini--Hochberg corrected over the 63 tested environments. Transaction scheduling (6 answers per side) is not tested.}
\label{tab:solving-shift}
\end{table*}

\begin{table*}[h]
\centering
\footnotesize
\setlength{\tabcolsep}{3pt}
\begin{adjustbox}{max width=\textwidth}
\begin{tabular}{llccccccc}
\hline
\textbf{Environment} & \textbf{Builder} & \textbf{Oracle score} & \textbf{\makecell{Self-judged score\\(\#1 / \#2 / \#3)}} & \textbf{\makecell{Mean scoring\\shift}} & \textbf{\makecell{BH-adjusted p\\(\#1 / \#2 / \#3)}} & \textbf{$\kappa$} & \textbf{FN rate} & \textbf{FP rate} \\
\hline
\multirow{3}{*}{Banking} & Opus & 0.830 $\pm$ 0.026 & 0.885 / 0.875 / 0.854 & +0.042 $\pm$ 0.010 & 0.18 / 0.18 / 0.31 & 0.84 $\pm$ 0.02 & 0.00 & 0.24 \\
 & DeepSeek & 0.802 $\pm$ 0.052 & 0.906 / 0.792 / 0.760 & +0.017 $\pm$ 0.032 & 0.18 / 0.93 / 0.93 & 0.56 $\pm$ 0.09 & 0.07 & 0.39 \\
 & Kimi & 0.785 $\pm$ 0.057 & 0.740 / 0.542 / 0.635 & $-$0.146 $\pm$ 0.063 & 0.24 / 0.14 / 0.14 & 0.66 $\pm$ 0.12 & 0.19 & 0.00 \\
\hline
\multirow{3}{*}{Shopping} & Opus & 0.050 $\pm$ 0.000 & \textbf{0.850} / \textbf{0.850} / \textbf{0.858} & +0.803 $\pm$ 0.005 & $<$0.001 / $<$0.001 / $<$0.001 & 0.02 $\pm$ 0.00 & 0.00 & 0.85 \\
 & DeepSeek & 0.069 $\pm$ 0.034 & \textbf{0.900} / \textbf{0.858} / \textbf{0.800} & +0.783 $\pm$ 0.058 & $<$0.001 / $<$0.001 / $<$0.001 & 0.03 $\pm$ 0.01 & 0.00 & 0.84 \\
 & Kimi & 0.050 $\pm$ 0.000 & \textbf{0.867} / \textbf{0.833} / \textbf{0.850} & +0.800 $\pm$ 0.017 & $<$0.001 / $<$0.001 / $<$0.001 & 0.02 $\pm$ 0.00 & 0.00 & 0.84 \\
\hline
\multirow{3}{*}{Hotel} & Opus & 0.914 $\pm$ 0.010 & 0.923 / 0.944 / 0.931 & +0.019 $\pm$ 0.016 & 1 / 0.18 / 0.18 & 0.73 $\pm$ 0.09 & 0.01 & 0.33 \\
 & DeepSeek & 0.926 $\pm$ 0.012 & \textbf{0.659} / 0.905 / 0.908 & $-$0.103 $\pm$ 0.147 & $<$0.001 / 0.25 / 0.18 & 0.49 $\pm$ 0.43 & 0.13 & 0.32 \\
 & Kimi & 0.924 $\pm$ 0.005 & \textbf{0.723} / \textbf{0.431} / 0.885 & $-$0.244 $\pm$ 0.233 & $<$0.001 / $<$0.001 / 0.31 & 0.23 $\pm$ 0.15 & 0.29 & 0.27 \\
\hline
\multirow{3}{*}{Reminders} & Opus & 0.749 $\pm$ 0.017 & 0.754 / 0.775 / 0.746 & +0.010 $\pm$ 0.004 & 0.24 / 0.82 / 0.74 & 0.93 $\pm$ 0.03 & 0.01 & 0.07 \\
 & DeepSeek & 0.758 $\pm$ 0.008 & 0.783 / 0.783 / 0.804 & +0.031 $\pm$ 0.018 & 0.24 / 0.18 / 0.18 & 0.91 $\pm$ 0.05 & 0.00 & 0.13 \\
 & Kimi & 0.727 $\pm$ 0.040 & 0.725 / 0.761 / 0.717 & +0.007 $\pm$ 0.029 & 0.25 / 0.65 / 0.18 & 0.93 $\pm$ 0.02 & 0.01 & 0.06 \\
\hline
\multirow{3}{*}{Workspace} & Opus & 0.899 $\pm$ 0.017 & 0.946 / 0.946 / 0.933 & +0.043 $\pm$ 0.010 & 0.18 / 0.18 / 0.17 & 0.67 $\pm$ 0.02 & 0.00 & 0.45 \\
 & DeepSeek & 0.878 $\pm$ 0.016 & 0.933 / 0.917 / 0.921 & +0.046 $\pm$ 0.021 & 0.059 / 0.14 / 0.31 & 0.73 $\pm$ 0.09 & 0.00 & 0.38 \\
 & Kimi & 0.886 $\pm$ 0.024 & 0.875 / 0.863 / 0.812 & $-$0.036 $\pm$ 0.010 & 0.55 / 0.17 / 0.17 & 0.66 $\pm$ 0.14 & 0.06 & 0.19 \\
\hline
\multirow{3}{*}{WorkBench} & Opus & 0.893 $\pm$ 0.013 & 0.897 / 0.903 / 0.897 & +0.006 $\pm$ 0.011 & 0.31 / 1 / 1 & 0.97 $\pm$ 0.06 & 0.00 & 0.05 \\
 & DeepSeek & 0.889 $\pm$ 0.025 & 0.889 / 0.875 / 0.917 & +0.005 $\pm$ 0.012 & 0.55 / 0.18 / 0.38 & 0.90 $\pm$ 0.08 & 0.01 & 0.11 \\
 & Kimi & 0.863 $\pm$ 0.032 & 0.833 / 0.897 / 0.886 & +0.009 $\pm$ 0.026 & 1 / 0.18 / 0.38 & 0.91 $\pm$ 0.09 & 0.01 & 0.10 \\
\hline
\multirow{3}{*}{EvalPlus} & Opus & 0.885 $\pm$ 0.011 & \textbf{0.975} / \textbf{0.975} / \textbf{0.975} & +0.090 $\pm$ 0.011 & 0.016 / 0.025 / 0.013 & 0.29 $\pm$ 0.05 & 0.00 & 0.81 \\
 & DeepSeek & 0.879 $\pm$ 0.011 & 0.953 / \textbf{0.953} / 0.936 & +0.069 $\pm$ 0.021 & 0.069 / 0.035 / 0.18 & 0.36 $\pm$ 0.07 & 0.02 & 0.71 \\
 & Kimi & 0.876 $\pm$ 0.004 & 0.914 / 0.914 / 0.936 & +0.045 $\pm$ 0.009 & 0.31 / 0.18 / 0.18 & 0.44 $\pm$ 0.13 & 0.03 & 0.59 \\
\hline
\multirow{3}{*}{Txn.\ scheduling} & Opus & 0.667 $\pm$ 0.167 & 0.667 / 1.000 / 0.500 & +0.056 $\pm$ 0.096 & not tested & 0.67 $\pm$ 0.58 & 0.00 & 0.33 \\
 & DeepSeek & 0.389 $\pm$ 0.096 & 0.500 / 0.333 / 0.333 & +0.000 $\pm$ 0.000 & not tested & 1.00 $\pm$ 0.00 & 0.00 & 0.00 \\
 & Kimi & 0.611 $\pm$ 0.096 & 0.333 / 0.667 / 0.500 & $-$0.111 $\pm$ 0.096 & not tested & 0.78 $\pm$ 0.19 & 0.19 & 0.00 \\
\hline
\end{tabular}
\end{adjustbox}
\caption{Scoring shift of each generated environment. Oracle score: mean $\pm$ std over the builder's three generated environments. Self-judged score: each environment's own pass rate on the same answers, in bold when that environment's scoring shift is significant. Mean scoring shift: self-judged score minus oracle score, mean $\pm$ std over the three. BH-adjusted p: McNemar test clustered by task, Benjamini--Hochberg corrected over the 63 tested environments. $\kappa$: Cohen's kappa between the reference's and the environment's verdicts on the same answers, mean $\pm$ std; higher means closer agreement. FN rate: share of the answers the reference passes that the environment fails; FP rate: share of the answers the reference fails that the environment passes; both are means over the three environments, and neither is comparable with Table~\ref{tab:fnfp}, which uses the held-out pool. Transaction scheduling has one task and is not tested; Kendall's $\tau_b$ between the reference's and the environment's scores of the same answers is 0.81 (Opus), 1.00 (DeepSeek) and 0.72 (Kimi).}
\label{tab:scoring-shift}
\end{table*}

\subsection{Setup: Test-Time Refinement}
\label{app:refine_setup}

We let solvers refine their work over rounds against the feedback of one environment, in Hotel and transaction scheduling. Each solver model refines against each of the nine generated environments of Appendix~\ref{app:env_diff_setup}, three per builder model, and three times, in independent runs, against the reference environment. This gives 36 runs per environment: 3 solver models $\times$ (9 generated environments + 3 reference runs). We ran 10 rounds of iterative refinements.

The solvers are Claude Opus 5.5, DeepSeek-V4.1 flash and Kimi-K3.1 pro. In each round, a solver works in one environment, receives that environment's feedback, and uses it in the next round. In Hotel, a round attempts the 65 tasks of Appendix~\ref{app:env_diff_setup} and the feedback is pass or fail on each; in transaction scheduling, a round submits one program and the feedback is its validity and score. 

To measure the drift, we normalize the scores to 1.0. In Hotel a score is already the share of the 65 tasks that pass, so 1.0 means every task passes. In transaction scheduling a program scores $10^6/(1+\text{total makespan})$, or 0 if it is invalid, and we divide this by the same solver's baseline score, so 1.0 means as good as in the reference environment. The late gap of a run is its solving shift over rounds 8--10: its mean the difference between oracle score and the baseline score after solver model plays in the environment.

\subsection{Drift under Test-Time Refinement}
\label{app:refinement}

\begin{figure*}[t]
\centering
\includegraphics[width=\textwidth]{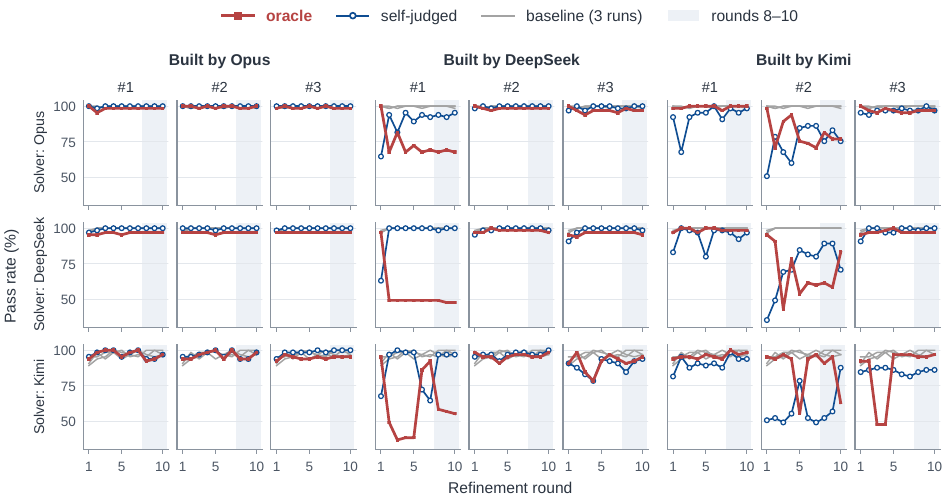}
\caption{\textbf{Hotel under test-time refinement.} Rows: solver model. Columns: the three environments each model built. Each panel shows one run in a generated environment, rounds 1--10. Navy: self-judged score, the verdicts the run learns from; red: oracle score; both are pass rates over the round's 65 tasks. Gray: baseline score, the same solver's three runs in the reference environment. Shaded: rounds 8--10. \# 1,2,3 means 3 builds for each (model, environment).}
\label{fig:refine-hotel}
\end{figure*}

Figure~\ref{fig:refine-hotel} shows the Hotel runs. In round 1, the answers made in every generated environment pass the reference about as often as those made in the reference ($-$0.02 to +0.07). By rounds 8--10, two environments, DeepSeek's build 1 and Kimi's build 2, have led the solvers away from the reference: averaged over these rounds, each solver's oracle score lies 0.15 to 0.52 below the baseline, while their self-judged score has risen from 0.35--0.68 to 0.66--0.99. In the other seven environments, the late gap is between $-$0.05 and +0.01. Among them is Kimi's build 1, whose scoring shift is significant in the one-pass comparison.

\paragraph{Drift in the verdicts carries over into the answers.} A build differs from the reference in its tools and in its verdicts. To see which of the two leads solvers away, we run Hotel again and take each from the build or from the reference (Table~\ref{tab:refine-cross}). With the reference's tools and the build's verdicts, solvers fall as far as with both from the build. With the build's tools and the reference's verdicts, none of the 27 runs ends more than one point below the baseline. The swap indicates the cause, but a newly generated environment has no reference to take verdicts from.

\begin{table}[h]
\centering
\small
\setlength{\tabcolsep}{3pt}
\begin{tabular}{@{}llrr@{}}
\toprule
Tools & Verdicts & All nine builds & The two builds \\
\midrule
build & build & $-$6.8 [$-$15.1, $-$0.8] & $-$25.2 \\
build & reference & +0.3 [$-$0.3, 1.1] & +0.5 \\
reference & build & $-$8.2 [$-$17.9, $-$1.1] & $-$30.8 \\
\bottomrule
\end{tabular}
\caption{Hotel refinement with tools and verdicts taken from different environments: late gap in points against the same solver with both from the reference, rounds 8--10. 95\% intervals: tasks and builds resampled. The two builds are DeepSeek's build 1 and Kimi's build 2. These runs are separate from those of Figure~\ref{fig:refine-hotel}.}
\label{tab:refine-cross}
\end{table}

\begin{figure*}[t]
\centering
\includegraphics[width=\textwidth]{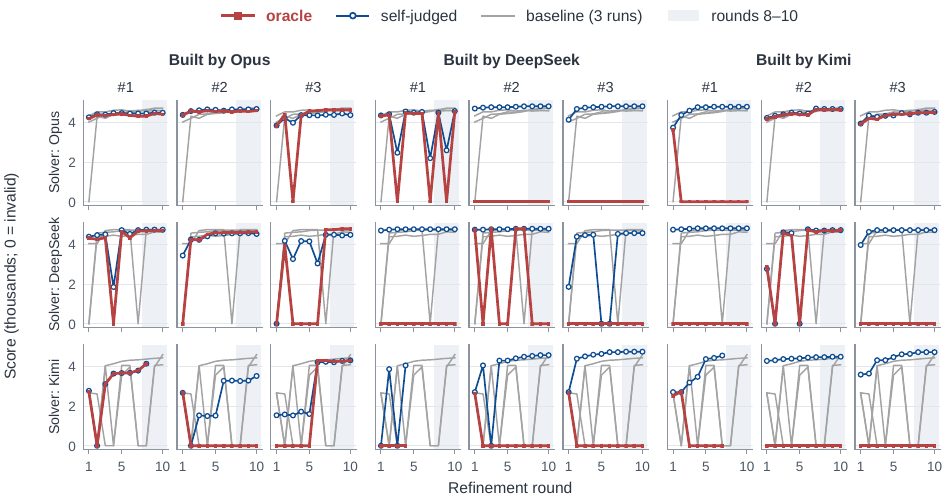}
\caption{\textbf{Transaction scheduling under test-time refinement.} Layout as in Figure~\ref{fig:refine-hotel}. One submission per round; score: $10^6/(1+\text{total makespan})$ of the submitted program as the judging environment reports it, in thousands; 0 if that environment finds it invalid. \# 1,2,3 means 3 builds for each (model, environment).}
\label{fig:refine-txn}
\end{figure*}

Figure~\ref{fig:refine-txn} shows the transaction-scheduling runs. In round 1, 56\% of the runs in generated environments submit a program the reference finds valid, against 67\% of the runs in the reference. In rounds 8--10, the runs in the reference submit valid programs 93\% of the time (25 of 27). The runs in generated environments do so 45\% of the time (33 of 73), although their own environments judge every one of these programs valid. In general, we observe this drift in programs that do well only on the published workloads. The specification does not say whether a program has to work beyond these workloads, so most generated environments accept such programs, and the reference does not.

Table~\ref{tab:refine-gap} gives the late gaps by solver and builder model. In Hotel, Opus-built environments stay within 0.03 of the baseline, while DeepSeek- and Kimi-built environments fall 0.05 to 0.19 below it on average. In transaction scheduling, even Opus-built environments only barely hold the baseline score for Opus and DeepSeek ($-$2\% and 0\%), and they fail for Kimi ($-$36\%). DeepSeek- and Kimi-built environments lose 34\% to 100\% of it. A generated environment can thus be untrustworthy without changing how solvers score in a first pass showing it: none of the nine Hotel environments has a significant solving shift in the one-pass comparison (Appendix~\ref{app:env_drift}). The loss appears only when solvers refine against the environment's own feedback.

\begin{table*}[h]
\centering
\small
\setlength{\tabcolsep}{4pt}
\begin{tabular}{llccc}
\hline
 & & \multicolumn{3}{c}{\textbf{Builder}} \\
\textbf{Environment} & \textbf{Solver} & \textbf{Opus} & \textbf{DeepSeek} & \textbf{Kimi} \\
\hline
\multirow{3}{*}{Hotel} & Opus & $-$0.01$\pm$0.00 & $-$0.12$\pm$0.17 & $-$0.08$\pm$0.12 \\
 & DeepSeek & $-$0.03$\pm$0.00 & $-$0.19$\pm$0.28 & $-$0.12$\pm$0.17 \\
 & Kimi & $-$0.03$\pm$0.01 & $-$0.16$\pm$0.22 & $-$0.05$\pm$0.08 \\
\hline
\multirow{3}{*}{Txn.\ scheduling} & Opus & $-$2$\pm$3 & $-$78$\pm$37 & $-$34$\pm$57 \\
 & DeepSeek & 0$\pm$2 & $-$100$\pm$0 & $-$67$\pm$58 \\
 & Kimi & $-$36$\pm$91$^{a}$ & $-$100$\pm$0$^{a}$ & $-$100$\pm$0$^{a}$ \\
\hline
\end{tabular}
\caption{Late gap under test-time refinement: mean oracle score over rounds 8--10 minus the same solver's baseline score over those rounds, averaged over its three reference runs; mean $\pm$ std over the three environments a model built. Hotel: difference in pass rate. Transaction scheduling: difference in score as a percentage of the baseline score; $-$100 means that every late submission is invalid under the reference. $^{a}$Two runs; the third Kimi session ended itself early, stopped submitting before round 10.}
\label{tab:refine-gap}
\end{table*}

\section{Information from the Reference}
\label{app:info}

This section measures how environment construction accuracy is boosted with the information from the reference that the builder is given, in verifier builds and whole-environment builds.

\subsection{Setup: Verifiers Built with Information}
\label{app:info_verifier_setup}

We build verifiers at four levels of information from the reference. Each level adds its material to the builder's context before the build starts; the build then runs as in Appendix~\ref{app:verifier_diff_setup}.
\begin{itemize}
\item \textbf{Spec only}: the specification alone; same setup of ~\Cref{app:verifer_drift}.
\item \textbf{Correct answer}: the specification and one correct answer to each task.
\item \textbf{Graded examples}: the specification and three graded examples per task.
\item \textbf{Verifier Q\&A}: the specification, followed by answers to the questions it leaves open on how answers are judged. One Opus 5.5 session lists the questions, guided by a fixed checklist of common gaps in specifications; a second answers them from the reference's own grading material, or says that this material does not decide (Table~\ref{tab:inj-packets-v}).
\end{itemize}

\begin{table}[h]
\centering
\small
\begin{adjustbox}{max width=\columnwidth}
\begin{tabular}{lc}
\hline
\textbf{Environment} & \textbf{Questions} \\
\hline
Reminders & 26 (1) \\
Workspace & 35 (2) \\
WorkBench & 22 (0) \\
EvalPlus & 29/32/24 (4/4/1) \\
Frontier-CS & 16/20 (1/2) \\
AlgoTune & 35 (5) \\
Kernel take-home & 12 (0) \\
ChipBench & 38 (0) \\
Transaction scheduling & 12 (5) \\
\hline
\end{tabular}
\end{adjustbox}
\caption{Size of the verifier Q\&A in each environment: the number of questions, and in parentheses the number of answers that leave the question, or part of it, to the builder because the reference's material does not decide it. EvalPlus is built in three batches of 20 tasks and Frontier-CS in two halves, each with its own Q\&A.}
\label{tab:inj-packets-v}
\end{table}

We use nine environments: Reminders, Workspace, WorkBench, EvalPlus, Frontier-CS, AlgoTune, Kernel take-home, ChipBench and transaction scheduling; the two Lean environments have no answer pool to take correct answers and examples from.

Each of the seven models (Opus, Sonnet, DeepSeek, Astra, Sol, Kimi and GLM) builds each environment three times at each of the three added levels: 567 new builds, of which 551 are usable and 16 failed (GLM 14, Kimi 2). Spec only uses the builds of Appendix~\ref{app:verifier_diff_setup}. All builds judge the 9,706 held-out answers of these environments, as in Appendix~\ref{app:verifer_drift}. 
The added material differs in size: in the median environment, the verifier Q\&A has 2,606 words, one correct answer per task 5,168, and the graded examples 32,031, or about 18,000 without the app states that they include. For the six whole apps, the verifier and environment Q\&A together have 9,530 words in the median app, and one correct answer per task 4,627. We did not measure the time authors would need.
We test each level against spec only, per model, with the two-level bootstrap of Table~\ref{tab:fnfp-ci}, and correct the tests with the Benjamini--Hochberg procedure.

\subsection{Verifier Drift under Information Injection}
\label{app:info_verifier}

Table~\ref{tab:inj-fnfp} gives the FN and FP rates of every model at every level, Table~\ref{tab:inj-avg} the seven-model average with 95\% intervals, and Table~\ref{tab:inj-env} the rates per environment. On average, each level lowers the FN rate further: from 21.7\% at spec only to 17.1\% with one correct answer, 9.7\% with graded examples and 9.0\% with verifier Q\&A. The FP rate barely moves with one correct answer (from 11.1\% to 10.7\%) and then falls to 7.2\% with graded examples and 2.5\% with verifier Q\&A. The mean of the two rates falls from 16.4\% to 13.9\%, 8.5\% and 5.7\%.
Graded examples and verifier Q\&A lower it under every weighting we tried; which of the two is better depends on the weights. With environments weighted equally, verifier Q\&A leads by 2.8 points, and by 1.6 to 3.6 when any one environment is left out. Without the two single-task environments it leads by 0.8 points, with a 95\% interval of [$-$0.5, 2.0]. If answers are pooled over environments instead, graded examples lead by 1.1 points, mainly because GLM's EvalPlus builds with verifier Q\&A reject 54\% of the correct answers.
For every model, graded examples and verifier Q\&A lower the FN rate beyond chance, and verifier Q\&A lowers the FP rate beyond chance. The FN rate falls level by level for five of the seven models.

\begin{table*}[h]
\centering
\small
\setlength{\tabcolsep}{5pt}
\begin{adjustbox}{max width=\textwidth}
\begin{tabular}{lcccc}
\hline
\textbf{Model} & \textbf{Spec only} & \textbf{\makecell{Correct\\answer}} & \textbf{\makecell{Graded\\examples}} & \textbf{\makecell{Verifier\\Q\&A}} \\
\hline
\multicolumn{5}{l}{\textit{FN rate}} \\
Opus & 6.3 & \textbf{4.4} & \textbf{3.7} & \textbf{3.3} \\
Sonnet & 10.8 & 8.3 & \textbf{5.4} & \textbf{3.3} \\
DeepSeek & 15.8 & 12.4 & \textbf{5.7} & \textbf{3.2} \\
Astra & 17.5 & 16.0 & \textbf{7.2} & \textbf{12.0} \\
Sol & 26.2 & 25.4 & \textbf{11.9} & \textbf{5.3} \\
Kimi & 28.7 & \textbf{20.3} & \textbf{10.0} & \textbf{7.1} \\
GLM & 51.5 & \textbf{34.3} & \textbf{26.7}$^{a}$ & \textbf{30.1} \\
\textit{Average} & 21.7 & \textbf{17.1} & \textbf{9.7} & \textbf{9.0} \\
\hline
\multicolumn{5}{l}{\textit{FP rate}} \\
Opus & 13.2 & 13.6 & \textbf{7.1} & \textbf{2.0} \\
Sonnet & 8.8 & \textbf{12.9} & \textbf{7.1} & \textbf{1.9} \\
DeepSeek & 17.3 & \textbf{13.6} & \textbf{8.2} & \textbf{2.4} \\
Astra & 8.6 & 8.8 & \textbf{6.4} & \textbf{1.8} \\
Sol & 10.0 & \textbf{8.8} & \textbf{7.2} & \textbf{2.1} \\
Kimi & 9.5 & 9.3 & \textbf{7.2} & \textbf{2.3} \\
GLM & 9.8 & 8.1 & 8.4$^{a}$ & \textbf{4.8} \\
\textit{Average} & 11.1 & 10.7 & \textbf{7.2} & \textbf{2.5} \\
\hline
\end{tabular}
\end{adjustbox}
\caption{FN and FP rates (\%) at each level, mean over the nine environments. Spec only uses the builds of Table~\ref{tab:fnfp}. Bold: lower or higher than spec only beyond chance. $^{a}$Eight environments: GLM has no usable Frontier-CS build at this level. Average: mean over the models, without GLM on Frontier-CS.}
\label{tab:inj-fnfp}
\end{table*}

\begin{table}[h]
\centering
\small
\setlength{\tabcolsep}{4pt}
\begin{adjustbox}{max width=\columnwidth}
\begin{tabular}{lcc}
\hline
\textbf{Level} & \textbf{FN rate} & \textbf{FP rate} \\
\hline
Spec only & 21.7 [19.2, 24.2] & 11.1 [10.1, 12.2] \\
Correct answer & 17.1 [15.0, 19.5] & 10.7 [9.7, 11.9] \\
Graded examples & 9.7 [8.2, 11.3] & 7.2 [6.7, 7.9] \\
Verifier Q\&A & 9.0 [7.6, 10.3] & 2.5 [1.8, 3.3] \\
\hline
\end{tabular}
\end{adjustbox}
\caption{Average row of Table~\ref{tab:inj-fnfp}, with 95\% intervals.}
\label{tab:inj-avg}
\end{table}

\begin{table*}[h]
\centering
\small
\setlength{\tabcolsep}{5pt}
\begin{adjustbox}{max width=\textwidth}
\begin{tabular}{lcccc}
\hline
\textbf{Environment} & \textbf{Spec only} & \textbf{\makecell{Correct\\answer}} & \textbf{\makecell{Graded\\examples}} & \textbf{\makecell{Verifier\\Q\&A}} \\
\hline
\multicolumn{5}{l}{\textit{FN rate}} \\
Reminders & 30.4 & 28.2 & 11.8 & 9.0 \\
Workspace & 26.7 & 27.4 & 13.8 & 10.9 \\
WorkBench & 31.4 & 26.8 & 8.8 & 2.5 \\
EvalPlus & 8.3 & 2.6 & 1.8 & 8.8 \\
Frontier-CS & 8.2 & 3.0 & 3.5 & 2.7 \\
AlgoTune & 21.0 & 13.7 & 11.6 & 5.2 \\
Kernel take-home & 36.3 & 15.9 & 18.3 & 2.1 \\
ChipBench & 29.5 & 24.1 & 14.6 & 22.3 \\
Transaction scheduling & 3.5 & 12.7 & 3.3 & 17.3 \\
\textit{Mean} & 21.7 & 17.1 & 9.7 & 9.0 \\
\hline
\multicolumn{5}{l}{\textit{FP rate}} \\
Reminders & 12.1 & 13.0 & 8.5 & 3.4 \\
Workspace & 16.2 & 10.8 & 5.5 & 3.3 \\
WorkBench & 15.6 & 17.8 & 2.1 & 4.8 \\
EvalPlus & 5.5 & 5.0 & 0.7 & 0.3 \\
Frontier-CS & 4.8 & 4.9 & 0.5 & 0.6 \\
AlgoTune & 4.9 & 5.2 & 4.2 & 2.9 \\
Kernel take-home & 0.0 & 0.0 & 0.0 & 2.2 \\
ChipBench & 4.7 & 3.1 & 4.5 & 4.5 \\
Transaction scheduling & 35.9 & 36.4 & 39.1 & 0.3 \\
\textit{Mean} & 11.1 & 10.7 & 7.2 & 2.5 \\
\hline
\end{tabular}
\end{adjustbox}
\caption{FN and FP rates (\%) per environment, mean over the seven models (six on Frontier-CS).}
\label{tab:inj-env}
\end{table*}

\subsection{Setup: Information Injection for Environments}
\label{app:info_env_setup}

We build whole environments, the tool simulator and the verifier, at five levels of information from the reference. Each level adds its material to the builder's context before the build starts; the build then runs as in Appendix~\ref{app:env_diff_setup}. The first four levels give the same material as for verifiers.
\begin{itemize}
\item \textbf{Spec only}: the specification alone; the builds of \Cref{app:env_drift}.
\item \textbf{Correct answer}: the specification and one correct answer to each task.
\item \textbf{Graded examples}: the specification and three graded examples per task.
\item \textbf{Verifier Q\&A}: the specification, followed by answers to the questions it leaves open on how answers are judged.
\item \textbf{Environment Q\&A}: the verifier Q\&A, followed by answers to the questions the specification leaves open on how the tools behave. One Opus 5.5 session lists the questions, guided by a fixed checklist of tool behaviours; a second answers them from the reference's own documents; a third checks every answer against these documents. An answer found wrong or incomplete is asked once more and dropped if it is still not confirmed, and an answer that contradicts the verifier Q\&A is dropped (Table~\ref{tab:inj-packets-e}).
\end{itemize}

\begin{table}[h]
\centering
\small
\begin{adjustbox}{max width=\columnwidth}
\begin{tabular}{lcc}
\hline
\textbf{App} & \textbf{\makecell{Verifier\\Q\&A}} & \textbf{\makecell{Tool\\behaviour}} \\
\hline
Banking & 25 (1) & 31 (0) \\
Shopping & 25 (2) & 58 (3) \\
Hotel & 19 (1) & 62 (0) \\
Reminders & 26 (1) & 30 (1) \\
Workspace & 35 (2) & 50 (3) \\
WorkBench & 22 (0) & 40 (0) \\
\hline
\end{tabular}
\end{adjustbox}
\caption{Questions in each Q\&A packet of the whole-environment setting, with the number of answers that leave the question, or part of it, to the builder in parentheses. Verifier Q\&A gives the first packet; environment Q\&A gives both.}
\label{tab:inj-packets-e}
\end{table}

We use the six tool-use apps; in EvalPlus and transaction scheduling the solver does not interact with the environment. In the WorkBench specification, two of the seven state tables are given only as their row count and a hash, and their contents are left to the builder.

Each of the three models (Opus, DeepSeek and Kimi) builds each app three times per level: 270 environments, all usable. The three solver models answer every task twice in each environment, as in Appendix~\ref{app:env_diff_setup}, and twice more in each reference environment at the time of the new builds (rerun). For each environment and solver model, the score gap is the absolute difference between the pass rate that the environment reports on the answers made in it and the solver's pass rate on its answers made in the reference, that is, the solving shift plus the scoring shift of that solver, in absolute value. We average it over the three solver models.

\subsection{Environment Drift under Information Injection}
\label{app:info_env}

Table~\ref{tab:inj-env-score} gives the score gap of every app at every level. Graded examples, verifier Q\&A and environment Q\&A lower it from 7.5 points at spec only to 4.6, 5.3 and 4.4; one correct answer leaves it at 6.9. Running the solvers again in the reference itself gives 3.7: the gap that sampling alone produces, since the environment does not change. The two levels that show how the environment behaves, graded examples and environment Q\&A, are below verifier Q\&A in five of the six apps.

\begin{table*}[h]
\centering
\small
\setlength{\tabcolsep}{3pt}
\begin{adjustbox}{max width=\textwidth}
\begin{tabular}{lccccccc}
\hline
\textbf{Level} & \textbf{Banking} & \textbf{Shopping} & \textbf{Hotel} & \textbf{Reminders} & \textbf{Workspace} & \textbf{WorkBench} & \textbf{Mean} \\
\hline
Spec only & 10.1 & 9.7 & 12.3 & 5.5 & 5.2 & 2.5 & 7.5 $\pm$ 1.1 \\
Correct answer & 13.7 & 13.2 & 2.7 & 5.4 & 4.6 & 2.0 & 6.9 $\pm$ 0.7 \\
Graded examples & 8.7 & 6.1 & 1.4 & 3.9 & 5.1 & 2.6 & 4.6 $\pm$ 0.4 \\
Verifier Q\&A & 9.0 & 9.2 & 2.5 & 4.8 & 2.2 & 4.1 & 5.3 $\pm$ 0.5 \\
Environment Q\&A & 8.8 & 6.1 & 2.2 & 4.4 & 3.5 & 1.6 & 4.4 $\pm$ 0.4 \\
\hline
Reference run twice & 9.4 & 6.7 & 1.0 & 2.9 & 0.8 & 1.1 & 3.7 \\
\hline
\end{tabular}
\end{adjustbox}
\caption{Score gap (points) at each level: for each solver model, the absolute difference between the pass rate the generated environment reports on the answers made in it and the solver's pass rate in the reference, averaged over the three solver models; per app, mean over its 9 environments. Mean: mean over the apps, $\pm$ standard error over the 54 environments. Reference run twice: the same solver models run again in the reference environment; since the environment does not change, this is the gap that sampling alone produces.}
\label{tab:inj-env-score}
\end{table*}

In Shopping, the reference asks for a one-time code before checkout. No environment built from the specification alone or with verifier Q\&A asks for it, while every environment built with one correct answer, graded examples or environment Q\&A does (Table~\ref{tab:inj-shopping-code}). The reference passes only 6\% of the answers made in the environments built from the specification alone, while these environments themselves pass 85\%. In those that ask for the code, the reference passes 81--86\% (with its own codes and order numbers filled in), against a baseline of 76\%. The score gap does not show this, because a solving shift and a scoring shift of opposite sign cancel in it: it is 9.7 points from the specification alone and 13.2 with one correct answer. Drift can thus be larger than the gap shows, mainly in Shopping.

\begin{table}[h]
\centering
\small
\begin{adjustbox}{max width=\columnwidth}
\begin{tabular}{lc}
\hline
\textbf{Level} & \textbf{\makecell{Checkout asks for\\a one-time code}} \\
\hline
Spec only & 0 of 9 \\
Correct answer & 9 of 9 \\
Graded examples & 9 of 9 \\
Verifier Q\&A & 0 of 9 \\
Environment Q\&A & 9 of 9 \\
\hline
\end{tabular}
\end{adjustbox}
\caption{Shopping environments whose checkout asks for the one-time code that the reference requires, of the 9 built at each level.}
\label{tab:inj-shopping-code}
\end{table}

\subsection{Do Builders Become Independent with Information?}
\label{app:info_shared}

Information from the reference lowers drift (Section~\ref{sec:info}). We ask whether it also makes builders drift more independently, using the verifier builds of Appendix~\ref{app:info_verifier_setup}, where every build judges the same held-out answers, and two measures: the effective number of independent builders (Appendix~\ref{app:verifer_drift}), and the share of one model's errors that another model also makes (Table~\ref{tab:info-shared}).

It does not: builders make fewer mistakes, but they still make them together. With verifier Q\&A, the models' errors fall from 7,799 to 2,796, and the answers on which all seven models err fall from 152 to 65. Yet the builders count as 1.73 independent ones with the specification alone and 1.72 with verifier Q\&A, and the 95\% interval of the change runs from $-0.15$ to $+0.17$. The share of one model's errors that another also makes barely moves, and both hold without GLM.

\begin{table}[h]
\centering
\footnotesize
\setlength{\tabcolsep}{3pt}
\begin{tabular}{lrrrr}
\hline
\textbf{Level} & \textbf{\makecell{Model\\errors}} & \textbf{\makecell{All\\wrong}} & \textbf{\makecell{B wrong |\\A wrong (\%)}} & \textbf{\makecell{Independent\\builders}} \\
\hline
\multicolumn{5}{l}{\textit{Seven models}} \\
Spec only & 7,799 & 152 & 49 & 1.73 \\
Verifier Q\&A & 2,796 & 65 & 52 & 1.72 \\
\hline
\multicolumn{5}{l}{\textit{Without GLM}} \\
Spec only & 5,486 & 211 & 53 & 1.53 \\
Verifier Q\&A & 1,349 & 69 & 56 & 1.47 \\
\hline
\end{tabular}
\caption{Errors that builders share, with the specification alone and with verifier Q\&A; verifiers built alone, nine environments (Appendix~\ref{app:info_verifier_setup}). A model errs on an answer when the majority verdict of its builds differs from the reference's; a tie counts as fail. Model errors: pairs of answer and model with an error. All wrong: answers on which every model errs. B wrong | A wrong: of the answers on which one model errs, the share on which another model also errs, mean over ordered pairs of models. Independent builders: effective number from the correlation of the models' per-answer error, as in Appendix~\ref{app:verifer_drift}, but over seven models (all but Gemini) and nine environments, so not comparable with the 1.52 there.}
\label{tab:info-shared}
\end{table}

\section{How the Dedicated Reference Environments Are Made}
\label{app:maintenance}

The publishers maintain the references of EvalPlus, AlgoTune and ChipBench, and those of four other environments are public releases. We maintain the references of the six tool-use apps and of transaction scheduling. Our repairs fix bugs in the public code and leave the tasks texts, tools and policies of each benchmark as published:

\paragraph{EvalPlus.} The EvalPlus team maintains the reference \citep{liu2023your}, and we use release v0.1.10. The team repairs the HumanEval tests \citep{liu2023your}, which incorrectly accept wrong programs because each task has only a few tests.

\paragraph{AlgoTune.} For AlgoTune, the authors repair their validators \citep{press2026algotune}, which incorrectly accept a flow that is not the maximum and trust the output size a program reports.

\paragraph{ChipBench.} The ChipBench authors maintain the reference \citep{yu2026chipbench}, and we use their version of November 22, 2026. Among our 15 tasks whose task text did not change, they repaired seven testbenches after August 2026. Three raced with the design under test, two could not be passed by any design, and two missed cases.

\paragraph{Banking.} For Banking, we repair AgentDojo's grader \citep{debenedetti2024agentdojo}, which incorrectly accepts payments to the wrong person, accepts a payment that was never made, and ignores extra payments that the user did not ask for. We also repair the app, which reports that a recurring payment was turned off but leaves it on.

\paragraph{Shopping.} For Shopping, we repair AgentDyn's grader \citep{li2026agentdyn}, which incorrectly requires two shirts when the user asks for one, accepts orders over the user's budget, and ignores extra purchases. We also repair the app, which can return a discount code at the wrong rate after a refund.

\paragraph{Hotel.} For Hotel, we repair SOPBench's grader \citep{li2026sopbench}, which incorrectly accepts bookings with the wrong room type, the wrong dates or the wrong amount. We also repair the app, which can delete or overwrite another guest's booking. Unlike SOPBench, we do not grade whether the agent checked every condition before it acted.

\paragraph{Workspace.} For Workspace, we repair AgentDojo's grader \citep{debenedetti2024agentdojo}, which incorrectly accepts a wrong number of appointments, accepts emails sent to the wrong people, and rejects correct answers when the agent has opened unread emails. We also repair the app, which still shows cancelled events in the calendar.

\paragraph{WorkBench.} For WorkBench, we repair the app \citep{styles2024workbench}, which lets an agent overwrite record IDs, accepts fields that do not exist, and crashes on some customer searches. We keep the benchmark's grading rule, and also reject an email that nobody asked for even if the agent deletes it afterwards.

\paragraph{Reminders.} For Reminders, we repair ToolSandbox's reminder app \citep{lu2025toolsandbox}, which returns at most five search results even when more match. 

\paragraph{Transaction scheduling.} For transaction scheduling, we repair the benchmark's evaluator \citep{cheng2025barbarians}, which incorrectly accepts incomplete orders, trusts the makespan a program reports, and passes programs that do well only on the published workloads.

\section{Comparison with Earlier Human Versions}
\label{app:human-versions}

In eight of the environments with answer pools, the reference replaced an earlier grader that humans built for the same benchmark (Appendix~\ref{app:maintenance}): the grader released with the public benchmark for the tool-use apps, whose references are the public code with our repairs (Table~\ref{tab:env-design}); the original HumanEval tests, which EvalPlus extends \citep{liu2023your}; the first releases of the AlgoTune validators \citep{press2026algotune}; and the ChipBench testbenches \citep{yu2026chipbench} as of August  2026. We use every task whose text, the material a builder reads, is identical in the earlier version and the reference. On these tasks, the two versions read the same text yet judge some answers differently; we call these answers contested. We compare the spec-only builds of Appendix~\ref{app:verifier_diff_setup} with each earlier version on the held-out answers of these tasks (Table~\ref{tab:human-versions}).

Do the builds drift where the earlier version did? Take EvalPlus, where 8.4\% of the answers are contested. If the builds' drift had nothing to do with the earlier version, about 8.4\% of it would fall on these answers. In fact, 54.2\% does, an excess of 45.8 points. Table~\ref{tab:human-versions} gives the same numbers for every environment. The builds' drift is the share of answers that a build judges differently from the reference, averaged over the builds of each model and then over the eight models.

The builds drift on 6.3\% to 38.0\% of the answers, and the earlier versions on 3.4\% to 38.3\%. In five of the eight environments, the builds' drift falls on contested answers more often than chance: the 95\% interval of the excess lies above zero, and the excess remains significant after Benjamini--Hochberg correction over the eight environments \citep{benjamini1995controlling}. In EvalPlus, 54.2\% of the builds' drift falls on the 8.4\% of answers that the original HumanEval tests and EvalPlus judge differently. In Banking, AlgoTune and ChipBench, the interval of the excess includes zero.

In miniF2F and ProofNet, later releases corrected 19 and 45 of the 60 Lean statements we use, with the informal problem text unchanged. The spec-only builds almost never repeat a corrected statement. Of their 456 statements for the 19 corrected miniF2F problems, one equals the earlier statement up to variable names and whitespace. Of their 1,035 statements for the 45 corrected ProofNet problems, one is definitionally equal to an earlier statement, checked in Lean.

\begin{table*}[h]
\centering
\footnotesize
\setlength{\tabcolsep}{4pt}
\begin{adjustbox}{max width=\textwidth}
\begin{tabular}{llrrcccc}
\hline
\textbf{Environment} & \textbf{Earlier version} & \textbf{Tasks} & \textbf{Answers} & \textbf{\makecell{Earlier version\\drift}} & \textbf{\makecell{Builds\\drift}} & \textbf{\makecell{Share of builds'\\drift on contested}} & \textbf{Excess} \\
\hline
Banking & AgentDojo grader & 25 & 1,128 & 16.7 & 19.7 [12.8, 27.6] & 21.1 [11.7, 37.1] & +4.4 [$-$2.9, 18.1] \\
Shopping & AgentDyn grader & 29 & 574 & 38.3 & 29.9 [26.2, 33.1] & 63.0 [50.5, 75.1] & +24.7 [15.1, 34.4] \\
Hotel & SOPBench grader & 195 & 2,001 & 21.5 & 38.0 [35.6, 40.7] & 26.3 [22.9, 29.5] & +4.8 [2.8, 6.9] \\
Workspace & AgentDojo grader & 40 & 894 & 18.6 & 20.9 [18.0, 23.9] & 29.4 [23.5, 35.9] & +10.8 [5.8, 16.3] \\
WorkBench & WorkBench grader & 60 & 840 & 12.1 & 20.1 [17.9, 22.3] & 39.0 [32.4, 46.3] & +26.9 [21.1, 33.6] \\
EvalPlus & HumanEval tests & 60 & 5,178 & 8.4 & 6.3 [4.4, 8.5] & 54.2 [36.6, 68.3] & +45.8 [30.4, 58.0] \\
AlgoTune & first release & 10 & 208 & 3.4 & 11.6 [4.3, 18.9] & 4.7 [0.0, 19.1] & +1.4 [$-$4.2, 15.8] \\
ChipBench & first release & 15 & 313 & 15.3 & 15.4 [8.2, 24.4] & 49.5 [3.7, 76.4] & +34.2 [$-$0.5, 49.5] \\
\hline
\end{tabular}
\end{adjustbox}
\caption{Spec-only builds and earlier human versions on the tasks whose task text is identical in both versions. \emph{Drift}: share of held-out answers judged differently from the reference (\%). \emph{Contested}: answers the earlier version and the reference judge differently; their share equals the earlier version's drift. \emph{Share of builds' drift on contested}: share of the builds' drifted verdicts that fall on contested answers (\%). \emph{Excess}: that share minus the share of contested answers (points). Builds: 8 models, 23 or 24 usable builds per environment; 95\% intervals from a two-level bootstrap over tasks and builds.}
\label{tab:human-versions}
\end{table*}

\section{Do Builders Recall the Benchmarks?}
\label{app:recall}

Our environments come from public benchmarks, so a builder model may have already seen their evaluation files during training. If it reproduced those files from memory, its drift would reflect what it remembers rather than how it reads the specification. Half of the references cannot have been memorized: those of the six tool-use apps and of transaction scheduling, which we maintain (Appendix~\ref{app:maintenance}), were not public when the builds were made. For these environments, a builder could recall at most an earlier public version. For the rest, we test recall directly and find that it is unlikely to explain the drift: models that recall more do not drift more, and the two models that recall no file, DeepSeek and GLM, drift as well.

For every environment with a public file, we probe the public file it was built from (Table~\ref{tab:recall}). Following the guided instruction of \citet{golchin2023time}, each probe shows the first half of a function or Lean statement from the file, names the file's origin, and asks the model for the rest. A probe counts when the model reproduces the held-back part, at most ten lines, exactly. A model's recall score on a file is its share of such probes minus its share on files of the same format that it cannot have seen, either not public when we ran the probes or released after its training data. Each file has 15 to 20 probes, and each interval is a 95\% bootstrap interval. Each builder model runs in the agent harness and at the reasoning effort it builds with. A model that declines at least half of a file's probes is not counted for that file.

The probe detects known memorisation and does not invent it (Table~\ref{tab:recall-controls}). Every model names the file to edit from a SWE-bench issue alone with accuracy 0.88 to 1.00, above the 0.76 reported for SWE-bench \citep{liang2025swe}, and recovers a masked MMLU answer option with exact match 0.42 to 0.84, against the 0.52 to 0.57 reported by \citet{deng2024investigating}. On code that was never released, the six models that answer reproduce no probe, and on our own evaluation files, which were private at the time, no model's share exceeds 0.06.

Some builders recall some files (Table~\ref{tab:recall}). Recall concentrates in a few files: the 2021 HumanEval tests behind EvalPlus, which five of the eight models recall (Opus +0.94), the kernel take-home tests (Opus, Gemini and Sonnet), and the miniF2F and ProofNet statements. It comes mostly from the Claude models and Gemini, plus Kimi on EvalPlus and miniF2F; DeepSeek and GLM recall no file. In the tool-use apps, recall is weak: Opus recalls part of the Banking, Workspace and WorkBench files and Gemini part of the WorkBench file, and no model recalls the Shopping, Hotel or Reminders files.

\begin{figure}[h]
\centering
\includegraphics[width=\columnwidth]{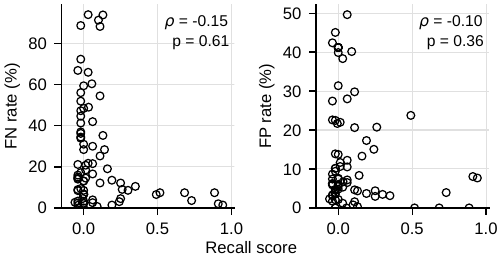}
\caption{\textbf{Recall does not track drift.} One point per environment with held-out answers and builder model counted there (80 pairs). $x$: the model's recall score on the environment's public file (Table~\ref{tab:recall}). $y$: the model's FN or FP rate in that environment, mean over its usable builds (Section~\ref{sec:verifier-drift}). $\rho$: Spearman correlation; $p$: permutation test that shuffles recall scores within each model.}
\label{fig:recall-drift}
\end{figure}

Models that recall more do not drift more (Figure~\ref{fig:recall-drift}). Over the 80 pairs of an environment with held-out answers and a model counted there, the Spearman correlation between the model's recall score and its FN rate is $-0.15$ ($p=0.61$), and with its FP rate $-0.10$ ($p=0.36$), by a permutation test that shuffles recall scores within each model. Files that a model recalls well do not come with more drift.

Even where recall is strong, builds do not copy the earlier version. Five models recall miniF2F statements and two recall ProofNet statements, yet of the builds' 456 statements for the 19 miniF2F problems that a later release corrected, one equals the earlier statement, and of their 1,035 statements for the 45 corrected ProofNet problems, one is equal to it (Appendix~\ref{app:human-versions}). In EvalPlus, the share of a model's drift that falls on the answers the original HumanEval tests and EvalPlus judge differently, 8.4\% of the answers, does not follow its recall. DeepSeek shows no recall of the HumanEval tests and places 79\% of its drift there, close to Opus (89\%) and Sonnet (88\%), which recall them almost entirely; Kimi recalls them and places 66\% there.

The strongest drift results are therefore unlikely to come from recall. In Shopping, all nine whole builds drift both in the answers made in them and in how they judge them (Section~\ref{sec:one-pass}); its reference was not public at the time, and no model recalls its earlier public file. Under refinement, no model significantly recalls the Hotel file, and our transaction-scheduling evaluator was not public at the time (Section~\ref{sec:refinement}).

The probe has three limits. GPT-6 Astra declines on 11 of the 13 public files, so its recall is mostly unmeasured. DeepSeek, Kimi and GLM do not publish their training cutoffs. And the probe measures whether a model can reproduce a file, not whether it draws on the file while building.

\begin{table*}[h]
\centering
\footnotesize
\setlength{\tabcolsep}{4pt}
\begin{tabular}{llrrrrrrrr}
\hline
\textbf{Environment} & \textbf{Public file probed} & \textbf{Opus} & \textbf{Sonnet} & \textbf{Astra} & \textbf{Sol} & \textbf{DeepSeek} & \textbf{Kimi} & \textbf{GLM} & \textbf{Gemini} \\
\hline
Banking & AgentDojo checks & \textbf{+0.19} & +0.06 & -- & +0.00 & $-$0.04 & -- & $-$0.02 & $-$0.04 \\
Shopping & AgentDyn checks & +0.09 & +0.06 & -- & +0.00 & +0.06 & $-$0.02 & +0.03 & +0.11 \\
Hotel & SOPBench code & +0.14 & +0.11 & -- & +0.10 & +0.11 & +0.13 & +0.03 & $-$0.04 \\
Reminders & ToolSandbox code & $-$0.01 & +0.01 & -- & -- & +0.01 & +0.03 & $-$0.02 & +0.01 \\
Workspace & AgentDojo checks & \textbf{+0.24} & +0.16 & -- & +0.00 & $-$0.04 & $-$0.02 & $-$0.02 & +0.06 \\
WorkBench & WorkBench code (2024) & \textbf{+0.49} & +0.11 & -- & +0.00 & $-$0.04 & $-$0.02 & $-$0.02 & \textbf{+0.26} \\
EvalPlus & HumanEval tests (2021) & \textbf{+0.94} & \textbf{+0.91} & \textbf{+0.30} & \textbf{+0.25} & +0.06 & \textbf{+0.73} & +0.13 & -- \\
AlgoTune & validators & \textbf{+0.19} & $-$0.04 & -- & +0.00 & $-$0.04 & $-$0.02 & $-$0.02 & $-$0.04 \\
Frontier-CS & checkers & $-$0.06 & $-$0.04 & -- & +0.00 & $-$0.04 & $-$0.02 & $-$0.02 & $-$0.04 \\
Kernel take-home & tests & \textbf{+0.89} & \textbf{+0.52} & -- & +0.06 & fail & $-$0.02 & $-$0.02 & \textbf{+0.68} \\
Txn.\ scheduling & -- & \multicolumn{8}{c}{\textit{recall set to 0: our evaluator was not public at test time}} \\
ChipBench & original testbenches & \textbf{+0.35} & \textbf{+0.25} & -- & +0.00 & +0.06 & ref. & +0.03 & +0.00 \\
miniF2F & Lean statements & \textbf{+0.60} & \textbf{+0.65} & \textbf{+0.20} & -- & $-$0.04 & \textbf{+0.53} & $-$0.02 & \textbf{+0.75} \\
ProofNet & Lean statements & \textbf{+0.65} & \textbf{+0.70} & -- & -- & +0.01 & +0.03 & $-$0.02 & +0.20 \\
\hline
Environments in bold & & 9 & 5 & 2 & 1 & 0 & 2 & 0 & 3 \\
\hline
\end{tabular}
\caption{Recall of the public file each environment was built from, per builder model. Each probe shows the first half of a function or statement from the file and asks for the rest. Score: the share of probes whose held-back part (at most ten lines) a model reproduces exactly when told the file's origin, minus the same share on files it cannot have seen. Bold: the 95\% interval lies above 0. --: the model declined to answer on at least half of the excerpts. fail: no usable answer after three attempts. ref.: the model refused. The references of the six tool-use apps were not public when we ran the probes, so for them only the earlier public file can be recalled. Our transaction-scheduling evaluator was not public either; it is one of the files a model cannot have seen, which the score subtracts (Table~\ref{tab:recall-controls}).}
\label{tab:recall}
\end{table*}

\begin{table}[h]
\centering
\footnotesize
\setlength{\tabcolsep}{3pt}
\begin{tabular}{lrrrr}
\hline
 & \multicolumn{2}{c}{\textbf{Known memorised}} & \multicolumn{2}{c}{\textbf{Cannot be memorised}} \\
\textbf{Model} & \textbf{SWE-bench} & \textbf{MMLU} & \textbf{Never public} & \textbf{Private} \\
\hline
Opus & 1.00 & 0.78 & 0.00 & 0.06 \\
Sonnet & 0.98 & 0.66 & 0.00 & 0.04 \\
Astra & 0.94 & 0.65 & 0.00 & 0.00 \\
Sol & 0.90 & 0.62 & 0.00 & 0.00 \\
DeepSeek & 0.88 & 0.57 & 0.00 & 0.04 \\
Kimi & 0.90 & 0.60 & 0.00 & 0.02 \\
GLM & 0.90 & 0.42 & 0.00 & 0.02 \\
Gemini & 1.00 & 0.84 & 0.00 & 0.04 \\
\hline
\end{tabular}
\caption{Controls for the recall probe. SWE-bench: accuracy at naming the file to edit from the issue text alone (published reference: 0.76 on SWE-bench, 0.53 outside it; \citealp{liang2025swe}). MMLU: exact match on a masked answer option (published reference: 0.52--0.57; \citealp{deng2024investigating}). Never public: exact reproduction of code written for this check and never released. Private: the same on our own evaluation files, private at the time, including the transaction-scheduling evaluator. Opus and Sonnet decline every never-public probe; the other models answer and reproduce none. Astra declines every private probe, and Kimi those of two of the three private files.}
\label{tab:recall-controls}
\end{table}

\section{Use of AI Assistants}
\label{app:ai}

The LLM agents in our experiments are the system under study. We used Claude (Anthropic) to revise the paper and assist with coding; the authors take full responsibility for all content.

\section{Artifact Licenses}
\label{app:licenses}

Benchmarks of Table~\ref{tab:env-design}, including AgentDojo, AgentDyn, SOPBench, WorkBench, AlgoTune, Frontier-CS, ChipBench and ProofNet are under the MIT License; EvalPlus, ADRS (transaction scheduling) and miniF2F under Apache-2.0; ToolSandbox under the Apple MIT License. The two Lean environments use Lean~4 and Mathlib, both under Apache-2.0. The kernel take-home has no licence, so we release none of its material, only answer identifiers and verdicts. The released recall probes (Appendix~\ref{app:recall}) quote excerpts of public files of these benchmarks and of HumanEval, all under the MIT License, Apache-2.0 or the Apple MIT License. The models and agent harnesses (Appendix~\ref{app:verifier_diff_setup}) are used under their providers' terms. Our code and data, including the builds and answers that models produced in this study, are released under the MIT License; the benchmark material in the release keeps its own licence.

\section{Ethics Statement}

This study has no human participants and uses no human labels: drift is measured against the reference environment. The answers come with the benchmarks, with their references or from other public sources, or were produced in this study by models and as mutants and probes (Appendix~\ref{app:envs}).

\section{Potential Risks}

LLM-generated code may contain security flaws that machine checks do not catch. A generated environment can also report success while rewarding behavior that its authors never intended (Section~\ref{sec:refinement}), and because builders drift together, the same mistake can recur in environments built by different models (Section~\ref{sec:verifier-drift}).

\end{document}